%% file: Qian.tex
\documentclass[letterpaper]{article} 
\usepackage[preprint]{aaai2027}
\usepackage[hyphens]{url} 
\usepackage{graphicx} 
\usepackage{natbib} 
\usepackage{caption} 
\usepackage{amsmath}
\usepackage{amssymb}
\usepackage{booktabs}
\usepackage{multirow}
\usepackage{array}

\title{PRISM: Rethinking the Imputation Pipeline for Irregular Multivariate Time Series Forecasting}
\author{
    Longjun Qian\textsuperscript{\rm 1},
    Yulong Wang\textsuperscript{\rm 1},
    Danda Paudel\textsuperscript{\rm 2},
    Kai Wang\textsuperscript{\rm 1}\corresponding
}

\affiliations{
    \textsuperscript{\rm 1}
    College of Computer Science, Nankai University, Tianjin 300350, China\\
    \textsuperscript{\rm 2}
    INSAIT, Sofia University, Sofia 1784, Bulgaria\\
    qianlongjun@mail.nankai.edu.cn,
    yl.wang@mail.nankai.edu.cn,\\
    danda.paudel@insait.ai,
    wangk@nankai.edu.cn
}
\begin{document}

\maketitle

\begin{abstract}
Irregular multivariate time series are characterized by observations at non-uniform intervals and pervasive variable-wise missingness, limiting the direct application of standard models that assume regularly sampled and fully observed inputs. Many imputation models are trained with heuristic masking strategies, often adopting random masks consistent with Missing Completely At Random (MCAR), which may inadequately capture structured real-world missingness. Moreover, they operate in value space, imposing a decode-then-re-encode pipeline on downstream models, which introduces a potential information bottleneck. To address these issues, we propose PRISM, a two-stage framework that combines learned observation-process modeling with direct latent state inference. First, a Temporal Point Process (TPP)-based Missingness Sampler treats each irregular observation as an event governed by learnable conditional intensity functions with cross-variable interactions, thereby generating structured training views that better match real-world observation patterns. Second, a Multi-Scale Latent-State Imputer aggregates irregular evidence at multiple temporal scales through locality-aware cross-attention with adaptive gating. Crucially, rather than decoding imputed values that downstream models must re-encode, PRISM directly outputs regular-grid latent states, bypassing the potential $d{\to}V{\to}d$ information bottleneck. Dual-view consistency and temporal coherence constraints further regularize these latent representations to enhance robustness. Extensive experiments on four real-world datasets demonstrate that PRISM consistently improves downstream forecasting performance over the evaluated imputation methods.
\end{abstract}

\section{Introduction}
Multivariate time series data arise ubiquitously in healthcare monitoring \citep{johnson2016mimic}, climate observation \citep{chen2025deep}, and financial analysis \citep{olivares2023joint}, where measurements are typically collected at irregular intervals with variable-specific missingness. However, conventional regular-grid implementations of time series models including Transformers \citep{DBLP:journals/corr/abs-2310-06625}, state-space models \citep{gu2024mamba2}, and recurrent networks \citep{hochreiter1997lstm} generally require preprocessing to handle such irregular data. While specialized architectures have been developed to process irregular inputs directly, the imputation paradigm decouples irregularity handling from downstream modeling, enabling the reuse of existing regular-grid models with compatible input interfaces. This compatibility makes imputation a versatile preprocessing choice.

\begin{figure}[t]
\centering
\includegraphics[width=0.85\columnwidth]{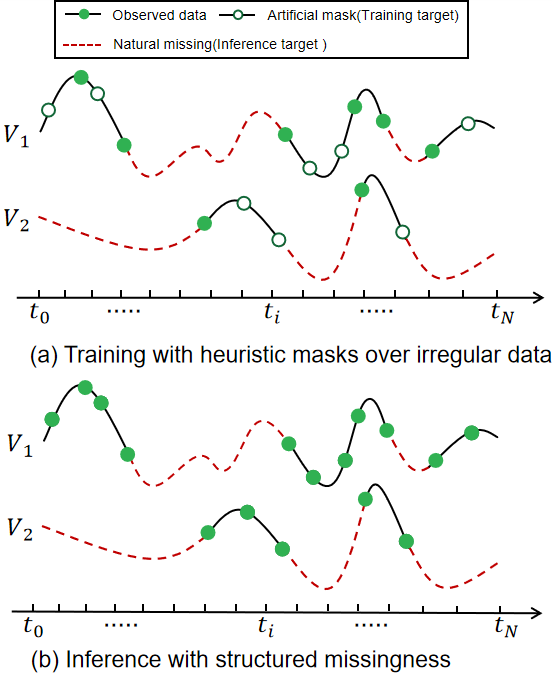}
\caption{Heuristic masking may induce distribution shift. (a) Training: uniform MCAR masking assigns equal masking probabilities to available observations; (b) Inference: real-world missingness exhibits variable-dependent patterns. This training--inference mismatch may degrade performance.}
\label{fig:mask_shift}
\end{figure}

Multivariate time series imputation has attracted growing research attention \citep{wang2025deep}. Early efforts relied on classical techniques such as linear interpolation, spline fitting, and temporal regularized matrix factorization \citep{yu2016temporal}. With advances in deep learning, neural architectures --- from attention mechanisms and generative frameworks to optimal transport alignment --- have achieved progressively stronger performance \citep{du2023saits, nie2024imputeformer, gao2025ssdts, wang2025pswi}. Despite this progress, several common design choices in existing imputation pipelines may limit their effectiveness under structured irregularity. Motivated by these observations, we focus on the following two limitations:
\begin{enumerate}
\renewcommand{\labelenumi}{(\roman{enumi})}
    \item \textbf{Heuristic training masks may induce distribution shift and lack observation-process grounding.} Many imputation models are trained using heuristic masks, often adopting random masking strategies consistent with \textbf{M}issing \textbf{C}ompletely \textbf{A}t \textbf{R}andom (\textbf{MCAR}) \citep{wang2025deep}. As illustrated in Figure~\ref{fig:mask_shift}, uniform random masking assigns equal masking probabilities to available observations, independently of their values. In contrast, real-world missingness can be structured and variable-dependent: different variables exhibit distinct temporal absence patterns driven by sensor failures or clinical protocols. When heuristic masks fail to reproduce these patterns, models may encounter distribution shift at inference, potentially degrading imputation performance. Moreover, predefined masks do not explicitly model the observed sampling process, limiting their ability to provide data-driven stochastic views for training under realistic observation patterns. Learning such a process can capture observable missingness structure without requiring identification of dependencies on unobserved values.
    
    \item \textbf{Decode-then-re-encode pipelines introduce a potential information bottleneck in downstream tasks.} The final stage of existing imputation pipelines typically decodes latent states back to the value space, outputting a regular time series that a downstream model must then re-encode into its own latent space. This decode-then-re-encode paradigm may introduce an information bottleneck: the $d$-dimensional latent representations learned by the imputation encoder are compressed into the value space of only $V$ variables when $V < d$. Consequently, some latent information may not be recoverable by the downstream encoder, although its relevance to downstream tasks depends on the learned representations. Detailed analysis is provided in Appendix~\ref{appendix:bottleneck}.
\end{enumerate}

To address the above problems, we propose \textbf{PRISM} (\textbf{P}osterior \textbf{R}egularized \textbf{I}mputation with \textbf{S}tructured \textbf{M}issingness), a two-stage framework that combines learnable observation-process modeling with posterior-inspired latent-state learning. For limitation (i), we replace heuristic masks with a learnable stochastic observation model. Specifically, we leverage the observation patterns learned by a TPP-based sampler during imputer training to construct irregular observations structurally similar to real-world patterns, aiming to mitigate the distribution shift between training and inference. Beyond addressing this mismatch, conditioning imputer training on stochastic views sampled from variable-wise conditional intensities $\bar{\lambda}^{(j)}(t \,|\, \mathcal{H}_t)$ provides data-driven supervision under learned observation patterns. Combined with distributional reconstruction and dual-view consistency, this encourages robust latent representations and predictive estimates of missing values. Here, posterior-inspired learning refers to inference conditioned on observed evidence and learned observation patterns, rather than explicit Bayesian posterior inference over $\mathbf{x}^{\mathrm{miss}}$. For limitation (ii), we propose a latent-state forwarding paradigm that redesigns the interface between imputation and downstream tasks. PRISM directly exports the imputer's internal $d$-dimensional latent grid states to downstream models, bypassing the $d \rightarrow V \rightarrow d$ transformation and avoiding the potential information bottleneck introduced by intermediate value-space decoding.

The key contributions of this paper are summarized as follows:

\begin{itemize}
    \item We propose PRISM, an irregular time-series imputer that employs a latent-state forwarding paradigm to bypass the potential value-space information bottleneck, yielding regular-grid latent representations for downstream models.
    \item We design a multivariate Temporal Point Process-based sampler that captures structured observation patterns by modeling variable-level conditional intensity functions and cross-variable interactions.
    \item Our empirical evaluation on four real-world datasets shows that PRISM outperforms the evaluated baselines on irregular time series forecasting.
\end{itemize}

\section{Related Work}

\subsection*{Time Series Imputation Methods}
Existing imputation methods can be broadly grouped into three categories. \textit{Continuous-time approaches}, such as ODE-based models \citep{rubanova2019latent, debrouwer2019gruodebayes} and optimal-transport alignment \citep{wang2025pswi}, handle irregular intervals via continuous dynamics or distributional matching, with potential computational or modeling constraints. \textit{Generative approaches}, including diffusion-based PriSTI \citep{liu2023pristi}, SSD-TS \citep{gao2025ssdts}, and CD2-TSI \citep{zhang2025cd2tsi}, capture uncertainty through iterative sampling at additional inference cost. \textit{Attention-based and representation-learning approaches}, such as ImputeFormer \citep{nie2024imputeformer} and ImputeINR \citep{li2025imputeinr}, leverage self-attention or implicit neural representations. Across these approaches, heuristic training masks may induce distribution shift when they differ from real-world observation patterns. PRISM addresses this mismatch through learned observation-process sampling.

\subsection*{Time Series Forecasting}
Forecasting methods differ in their treatment of input regularity. For regularly sampled data, Transformer-based models such as Informer \citep{zhou2021informer}, PatchTST \citep{nie2022patchtst}, and iTransformer \citep{DBLP:journals/corr/abs-2310-06625} capture temporal dependencies via attention, while MLP-based methods such as DLinear \citep{zeng2023dlinear} and SparseTSF \citep{lin2024sparsetsf} achieve competitive performance with simpler architectures. Specialized architectures such as Warpformer \citep{zhang2023warpformer} and tPatchGNN \citep{zhang2024irregular} directly handle irregular observations without a separate imputation step. In contrast, PRISM bridges irregular inputs and regular-grid forecasters through latent-state forwarding.

\subsection*{Temporal Point Processes}
Temporal Point Processes (TPPs) provide a probabilistic framework for modeling event timing in continuous time. Classical methods such as the Hawkes process \citep{hawkes1971point} characterize mutual excitation through parametric triggering functions. Neural TPPs leverage recurrent networks, attention, or differential equations to learn flexible conditional intensities, with Transformer-based models such as THP \citep{zuo2020transformer} capturing long-range dependencies. Recent surveys cover Bayesian, neural, and LLM-based formulations \citep{zhou2025advances} and deep spatiotemporal modeling \citep{cheng2026deep}. Unlike observation-time modeling for patient-state estimation \citep{fauber2018presentness}, interpolation-prediction networks \citep{shukla2019interpolation}, or continuous-discrete latent inference \citep{ansari2023ncdssm}, PRISM couples learned TPP training-mask sampling with direct latent handoff.

\section{Preliminaries}

\subsubsection{Irregular observations and missingness mask}\quad Due to sensor failures or heterogeneous sampling, only a subset of variables are observed at irregular time points. We denote the observation event sequence as $\mathcal{E} = \{(t_l, \mathbf{v}_l, \mathbf{m}_l)\}_{l=1}^{L}$, where $t_l$ is the timestamp of the $l$-th event, $\mathbf{v}_l \in \mathbb{R}^V$ is the observation vector, and $\mathbf{m}_l \in \{0, 1\}^V$ is a variable-level mask with $m_l^{(j)} = 1$ indicating observation and $m_l^{(j)} = 0$ indicating natural missingness. Artificial masking during training withholds available observations without introducing supervision at naturally missing entries. Event timestamps $\{t_l\}$ within $[0,T_{\mathrm{obs}}]$ need not align with the regular grid. A list of symbols is provided in Appendix~\ref{appendix:notation}.

\subsubsection{Temporal point processes}\quad A Temporal Point Process (TPP) provides a probabilistic framework for modeling event timestamps. Given the causal history $\mathcal{H}_t = \{(t_l, \mathbf{v}_l, \mathbf{m}_l) : t_l < t\}$, the instantaneous observation rate of variable $j$ is characterized by its conditional intensity:
\begin{equation}
\bar{\lambda}^{(j)}(t \mid \mathcal{H}_t) =
\lim_{\Delta t \to 0^+} \frac{P\big(\text{var } j \text{ in } [t, t+\Delta t) \mid \mathcal{H}_t\big)}{\Delta t}.
\end{equation}

\subsubsection{Time-series imputation}\quad Let $\mathbf{X} = [\mathbf{x}_1, \ldots, \mathbf{x}_T]^\top \in \mathbb{R}^{T \times V}$ denote a reference multivariate time series on a regular grid, where $\mathbf{x}_t \in \mathbb{R}^V$ is the value vector at the $t$-th grid step, and $\boldsymbol{\tau} = [\tau_1, \ldots, \tau_T]^\top$ satisfies $\tau_{t+1} - \tau_t = \Delta$ for a fixed interval $\Delta > 0$. Given an event sequence $\mathcal{E}$ and a target grid $\boldsymbol{\tau}$, conventional imputation methods estimate complete grid values as:
\begin{equation}
\hat{\mathbf{X}} = f_\theta(\mathcal{E}, \boldsymbol{\tau}) \in \mathbb{R}^{T \times V}.
\end{equation}
Downstream models must then re-encode these $V$-dimensional values, potentially introducing an information bottleneck when $V < d$. We instead estimate a $d_s$-dimensional latent state sequence on the regular grid ($d_s=d$ in our experiments):
\begin{equation}
\hat{\mathbf{H}} = g_\theta(\mathcal{E}, \boldsymbol{\tau}) \in \mathbb{R}^{T \times d_s}.
\end{equation}
where $\hat{\mathbf{H}}$ is directly forwarded to downstream models, while an auxiliary decoding head $\hat{\mathbf{X}} = \mathrm{Dec}(\hat{\mathbf{H}})$ provides value-space supervision on withheld entries with observed reference values during training.

\begin{figure*}[t]
\centering
\includegraphics[width=\textwidth]{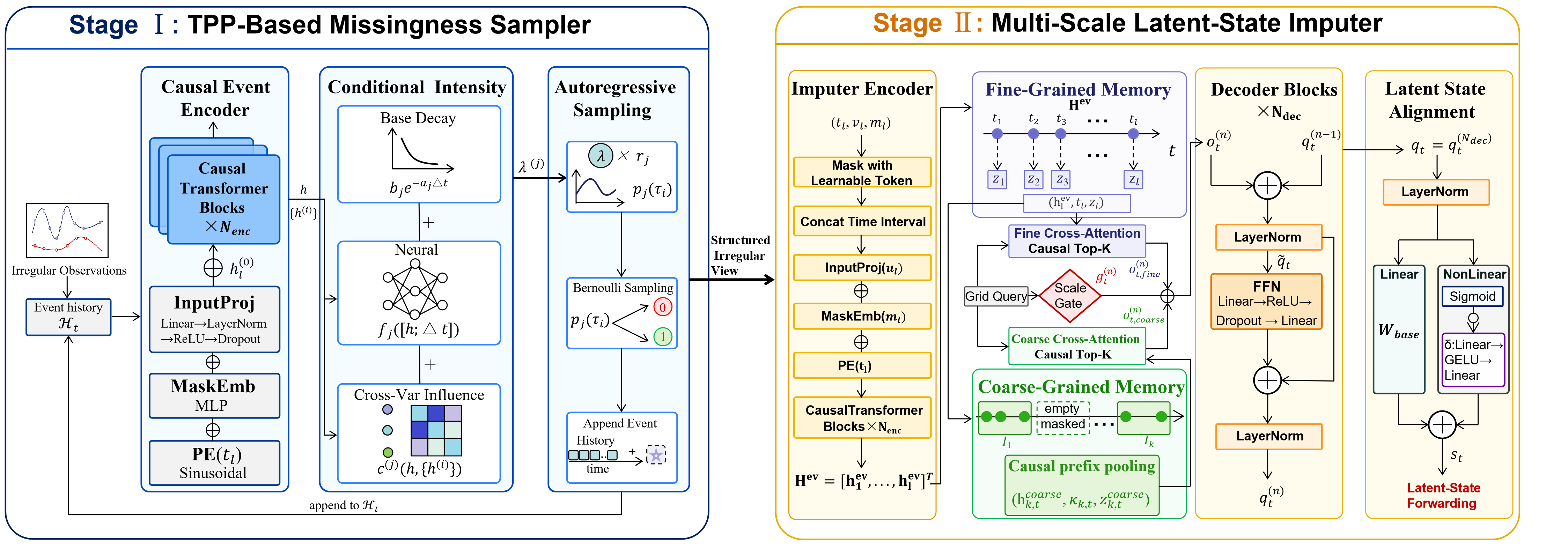}
\caption{Overview of PRISM. \textbf{Stage~I}: A TPP-based Missingness Sampler encodes event history, computes conditional intensity with cross-variable interaction, and autoregressively generates structured irregular views. \textbf{Stage~II}: A multi-scale imputer constructs fine- and coarse-grained memories from the irregular view, fuses them via locality-aware cross-attention with query-adaptive scale gating, and produces latent states $\mathbf{s}_t$ that are directly fed to downstream models. The raw intensity $\tilde{\lambda}^{(j)}$ is transformed to $\lambda^{(j)}=\mathrm{softplus}(r_j\tilde{\lambda}^{(j)})+\epsilon$ before sampling. In both memories, hidden states supply keys and values, timestamps determine causal retrieval and time bias, and variable evidence supplies variable bias. Scale gating forms a weighted sum of the two attention outputs. The symbol $\oplus$ denotes element-wise addition at ordinary addition nodes.}
\label{fig:overview}
\end{figure*}

\section{Methodology}

PRISM operates as a two-stage pipeline, as illustrated in Figure~\ref{fig:overview}. In Stage~I, a TPP-based Missingness Sampler learns the structured observation process from naturally irregular training data and generates irregular views from regular-grid sequences. In Stage~II, a multi-scale latent-state imputer infers regular-grid latent states through dual-scale evidence fusion and locality-aware cross-attention. These states are directly forwarded to downstream models, bypassing the potential bottleneck of value-space decoding and re-encoding.

\subsection{Stage I: TPP-based Missingness Sampler}

The sampler learns variable-specific observation rates, temporal gap/burst patterns and historical cross-variable dependence, rather than assuming a fixed missingness family. Once trained, it is frozen to generate structured irregular views during imputer training. It comprises a causal event encoder, a conditional intensity module with cross-variable interaction, and an autoregressive sampling procedure. Sampler fidelity and training effectiveness are evaluated in Appendices~\ref{appendix:sampler_quality} and~\ref{appendix:training_paradigm}.

\subsubsection{Causal Event Encoder}
\label{sec:encoder}

Given an irregular event sequence $\mathcal{E} = \{(t_l, \mathbf{v}_l, \mathbf{m}_l)\}_{l=1}^{L}$, the encoder constructs contextualized event representations from causal history. Unobserved entries of $\mathbf{v}_l$ are filled with a learnable missing token $\boldsymbol{\phi} \in \mathbb{R}^V$, giving $\tilde{\mathbf{v}}_l = \mathbf{m}_l \odot \mathbf{v}_l + (1 - \mathbf{m}_l) \odot \boldsymbol{\phi}$. Concatenating the inter-event time gap $\Delta t_l = t_l - t_{l-1}$ yields $\mathbf{u}_l = [\Delta t_l;\, \tilde{\mathbf{v}}_l] \in \mathbb{R}^{1+V}$. The input representation is:
\begin{equation}
\mathbf{h}_l^{(0)}
= \mathrm{InputProj}(\mathbf{u}_l)
+ \mathrm{MaskEmb}(\mathbf{m}_l)
+ \mathrm{PE}(t_l),
\end{equation}
where $\mathrm{InputProj}$ comprises a linear projection, layer normalization, ReLU, and dropout; $\mathrm{MaskEmb}$ encodes the observation mask via a two-layer MLP; and $\mathrm{PE}$ provides sinusoidal temporal positional encoding. The sequence $\{\mathbf{h}_l^{(0)}\}$ passes through $N_{\mathrm{enc}}$ causal Transformer blocks with upper-triangular masks, yielding the shared history encoding $\mathbf{h}_l \in \mathbb{R}^d$. Variable-specific representations are formed as $\mathbf{h}_l^{(j)} = \mathbf{h}_l + \eta \mathbf{e}_j$, where $\mathbf{e}_j \in \mathbb{R}^d$ is a learnable variable embedding and $\eta = 0.1$ prevents variable identity from dominating the shared representation.

\subsubsection{Conditional Intensity}

The conditional intensity characterizes the instantaneous
observation rate of variable $j$. Let $\mathbf{h}$ encode
the most recent event strictly before query time $t$, and
$\Delta t = t - t_{\mathrm{last}}$.
The raw intensity score comprises three terms:
\begin{equation}
\begin{aligned}
\tilde{\lambda}^{(j)}(t \mid \mathcal{H}_t)
&= \underbrace{b_j \exp(-a_j \Delta t)}_{\text{time-modulated base}}
+ \underbrace{f_j\!\left([\mathbf{h};\, \Delta t]\right)}_{\text{neural}} \\
&\quad + \underbrace{c^{(j)}\!\left(\mathbf{h},\, \{\mathbf{h}^{(i)}\}_{i \neq j}\right)}_{\text{cross-variable}},
\end{aligned}
\label{eq:intensity_raw}
\end{equation}
where $\mathbf{h}^{(i)} = \mathbf{h} + \eta \mathbf{e}_i$.
The base term models exponential decay with positive learnable
parameters $b_j = \mathrm{softplus}(\tilde{b}_j)>0$ and
$a_j = \mathrm{softplus}(\tilde{a}_j)>0$.
The neural term is a variable-specific two-layer MLP
($f_j: \mathbb{R}^{d+1} \to \mathbb{R}_{>0}$)
with Softplus output.
The cross-variable term aggregates influences from other variables:
\begin{equation}
c^{(j)}
= g(\mathbf{h}) \cdot \sum_{i \neq j}
\mathrm{softplus}(A_{ji})
\cdot \psi\!\left([\mathbf{h}^{(i)};\, \mathbf{e}_j;\, \mathbf{h}]\right),
\end{equation}
where $\psi: \mathbb{R}^{3d} \to \mathbb{R}$ is a shared
interaction MLP allowing signed effects,
$\mathbf{A} \in \mathbb{R}^{V \times V}$ is a learnable
influence matrix with non-negative weights via $\mathrm{softplus}$,
and $g(\mathbf{h}) = \sigma(\mathrm{MLP}_{\mathrm{gate}}(\mathbf{h}))
\in [0,1]$ modulates the cross-variable contribution.
Target specificity is preserved through $\mathbf{e}_j$
and the target row $\{A_{ji}\}_{i=1}^{V}$.

\subsubsection{Sampler Training}

The sampler maximizes a composite log-likelihood over
variable-wise observation processes sharing the causal history
$\mathcal{H}_t$, rather than a joint likelihood of simultaneous
observation patterns.
Over the observation window $[0, T_{\mathrm{obs}}]$,
the objective is:
\begin{equation}
\begin{aligned}
\mathcal{L}_{\mathrm{TPP}}
= \sum_{j=1}^{V} \Big(
& \sum_{l:\, m_l^{(j)}=1}
\log \lambda^{(j)}(t_l \mid \mathcal{H}_{t_l}) \\
& \quad - \int_{0}^{T_{\mathrm{obs}}}
\lambda^{(j)}(t \mid \mathcal{H}_t)\, \mathrm{d}t
\Big).
\end{aligned}
\end{equation}
Here $\lambda^{(j)} =
\mathrm{softplus}(r_j\tilde{\lambda}^{(j)})+\epsilon>0$,
with $r_j=\exp(\tilde r_j)>0$ and $\epsilon>0$.
Signed interactions remain in the raw score, while the positive
link ensures a strictly positive conditional intensity and
a well-defined log-likelihood.
Simultaneous observations contribute separate terms conditioned
on the same pre-event history.
We minimize $-\mathcal{L}_{\mathrm{TPP}}$ using Monte Carlo
integration and then freeze the sampler.
The rate $r_j$ is learned by the composite likelihood;
$\gamma_j=\mathrm{softplus}(\tilde{\gamma}_j)$ is subsequently
fitted by Bernoulli likelihood on training masks.
Sampling and BOS initialization are detailed in Appendix~\ref{appendix:sampling}.

\subsection{Stage II: Multi-Scale Latent-State Imputer}

The imputer maps an irregular event sequence $\mathcal{E}$ to $d_s$-dimensional latent states on the regular grid $\boldsymbol{\tau}$ for downstream models. During training, $\mathcal{E}$ is a structured irregular view from the frozen sampler; at inference, it is the observed input. The imputer encoder shares the sampler encoder's architecture but with independent parameters, producing event-level hidden states $\mathbf{H}^{\mathrm{ev}} = [\mathbf{h}_1^{\mathrm{ev}}, \ldots, \mathbf{h}_L^{\mathrm{ev}}]^\top \in \mathbb{R}^{L \times d}$.

\subsubsection{Dual-Scale Evidence Extraction}
\label{sec:dual_scale_extract}

To aggregate evidence under varying temporal densities, we construct two complementary memory banks for local and broader context.

\noindent\textit{Fine-grained memory.}\quad
The fine memory stores each event as $(\mathbf{h}_l^{\mathrm{ev}}, t_l, \mathbf{z}_l)$ at its original irregular timestamp, where $\mathbf{z}_l$ is a variable evidence feature:
\begin{equation}
\mathbf{z}_l
= \mathrm{ReLU}\!\left(
\mathrm{LayerNorm}(\mathbf{W}_z \mathbf{m}_l + \mathbf{b}_z)
\right) \in \mathbb{R}^{d}.
\end{equation}

\noindent\textit{Coarse-grained memory.}\quad
For query $\tau_t$, each bin $I_k$ of width $\Delta_{\mathrm{bin}}$
is pooled only over its causal prefix
$\mathcal{B}_k(t)=\{l:t_l\in I_k,\ t_l<\tau_t\}$:
\begin{equation}
\begin{aligned}
&\mathbf{h}_{k,t}^{\mathrm{coarse}}
= \frac{1}{|\mathcal{B}_k(t)|}
\sum_{l \in \mathcal{B}_k(t)} \mathbf{h}_l^{\mathrm{ev}}, \\
&\mathbf{z}_{k,t}^{\mathrm{coarse}}
= \frac{1}{|\mathcal{B}_k(t)|}
\sum_{l \in \mathcal{B}_k(t)} \mathbf{z}_l,
\quad
\kappa_{k,t}=\max_{l \in \mathcal{B}_k(t)} t_l.
\end{aligned}
\end{equation}
Empty prefixes are masked. Both banks share the triple
$(\mathbf{h}_i,\kappa_i,\mathbf{z}_i)$, and every included
event strictly precedes the query.

\subsubsection{Locality-Aware Cross-Attention}
\label{sec:local_attn}

Given a memory bank of triples $(\mathbf{h}_i, \kappa_i, \mathbf{z}_i)$, the cross-attention retrieves relevant evidence for each grid query while incorporating two inductive biases: temporal locality and observation richness. Each grid query is initialized as $\mathbf{q}_t^{(0)} = \mathrm{TimeMLP}(\tau_t)$, a two-layer network with ReLU and layer normalization, and is refined by $N_{\mathrm{dec}}$ decoder blocks. Within the $n$-th block, the query $\mathbf{q}_t^{(n-1)}$ attends to the memory as follows.

\noindent\textit{Local top-$K$ selection.}\quad
Rather than attending globally, each grid query at $\tau_t$ selects only the $K$ temporally closest causal memory items:
\begin{equation}
\mathcal{N}_K(t) = \operatorname*{arg\,top\text{-}K}_{i:\, \kappa_i < \tau_t}\; \bigl(-|\tau_t - \kappa_i|\bigr),
\end{equation}
where $\kappa_i$ is the item timestamp. This reduces the attention aggregation cost from $O(TL)$ to $O(TK)$, excluding retrieval.

\noindent\textit{Attention with dual bias.}\quad
For each query-key pair $(t, i)$ with $i \in \mathcal{N}_K(t)$, the attention score of head $h$ is:
\begin{equation}
\mathrm{score}_h(t,i)
= \frac{\mathbf{q}_{t,h}^\top \mathbf{k}_{i,h}}{\sqrt{d_k}}
+ b_{\mathrm{time}}^{(h)}(\Delta_{ti})
+ b_{\mathrm{var}}^{(h)}(\mathbf{z}_i),
\label{eq:dual_bias}
\end{equation}
where $\Delta_{ti} = \tau_t - \kappa_i$. The relative time bias $b_{\mathrm{time}}^{(h)}(\Delta_{ti}) = (\mathbf{W}_{\mathrm{time}})_{\beta(\Delta_{ti}),\, h}$ indexes a learnable per-head scalar from $\mathbf{W}_{\mathrm{time}} \in \mathbb{R}^{B_{\mathrm{time}} \times H}$, with $\beta(\cdot)$ mapping $\Delta_{ti}$ to logarithmic buckets for finer resolution near events. The variable evidence bias $b_{\mathrm{var}}^{(h)}(\mathbf{z}_i) = (\mathbf{W}_{\mathrm{var}}\mathbf{z}_i)_h$ with $\mathbf{W}_{\mathrm{var}} \in \mathbb{R}^{H \times d}$ encodes variable-level observation patterns. The scores are normalized via softmax over $\mathcal{N}_K(t)$:
\begin{equation}
\mathbf{o}_{t,h}
= \sum_{i \in \mathcal{N}_K(t)}
\frac{\exp(\mathrm{score}_h(t,i))}{\sum_{i' \in \mathcal{N}_K(t)} \exp(\mathrm{score}_h(t,i'))}\,
\mathbf{v}_{i,h}.
\end{equation}
Concatenating per-head outputs and projecting yields a scale-specific attention output. Applying this independently to fine and coarse memories (with potentially different $K$) produces $\mathbf{o}_{t,\mathrm{fine}}^{(n)}$ and $\mathbf{o}_{t,\mathrm{coarse}}^{(n)}$.

\subsubsection{Dual-Scale Evidence Fusion}
\label{sec:dual_scale_fuse}

\noindent\textit{Query-aware scale gate.}\quad
Given the two scale-specific outputs, a query-dependent gate maps $\mathbf{q}_t^{(n-1)}$ to a two-dimensional weight vector $\mathbf{g}_t^{(n)} = [g_{t,\mathrm{fine}}^{(n)},\, g_{t,\mathrm{coarse}}^{(n)}]$:
\begin{equation}
\begin{aligned}
\mathbf{g}_t^{(n)}
&= \mathrm{softmax}\bigl(\mathbf{W}_{g,2}\,
\mathrm{ReLU}(\mathbf{W}_{g,1}\mathbf{q}_t^{(n-1)}\\
&\qquad + \mathbf{b}_{g,1}) + \mathbf{b}_{g,2}\bigr), \\
\mathbf{o}_t^{(n)}
&= g_{t,\mathrm{fine}}^{(n)}\,\mathbf{o}_{t,\mathrm{fine}}^{(n)}
+ g_{t,\mathrm{coarse}}^{(n)}\,\mathbf{o}_{t,\mathrm{coarse}}^{(n)},
\end{aligned}
\end{equation}
where softmax ensures $g_{t,\mathrm{fine}}^{(n)} + g_{t,\mathrm{coarse}}^{(n)} = 1$, allowing each query to adapt the relative weights of local and broader evidence. The fused output $\mathbf{o}_t^{(n)}$ is integrated via a residual connection and a position-wise FFN, each with layer normalization:
\begin{equation}
\begin{aligned}
\tilde{\mathbf{q}}_t^{(n)} &= \mathrm{LN}\bigl(\mathbf{q}_t^{(n-1)} + \mathbf{o}_t^{(n)}\bigr), \\
\mathbf{q}_t^{(n)} &= \mathrm{LN}\bigl(\tilde{\mathbf{q}}_t^{(n)} + \mathrm{FFN}(\tilde{\mathbf{q}}_t^{(n)})\bigr).
\end{aligned}
\end{equation}
After $N_{\mathrm{dec}}$ blocks, the final output $\mathbf{q}_t = \mathbf{q}_t^{(N_{\mathrm{dec}})} \in \mathbb{R}^d$ is passed to the alignment module.

\subsubsection{Latent State Alignment}

The grid representation $\mathbf{q}_t$ is projected into the latent state space via a gated alignment module:
\begin{equation}
\mathbf{s}_t
= \mathbf{W}_{\mathrm{base}}\bar{\mathbf{q}}_t
+ \sigma\!\left(\mathbf{W}_{\mathrm{gate}}\bar{\mathbf{q}}_t + \mathbf{b}_{\mathrm{gate}}\right)
\odot \delta(\bar{\mathbf{q}}_t),
\end{equation}
where $\bar{\mathbf{q}}_t = \mathrm{LayerNorm}(\mathbf{q}_t)$, $\mathbf{W}_{\mathrm{base}} \in \mathbb{R}^{d_s \times d}$ is a linear base projection, and $\delta(\cdot)$ is a nonlinear residual path (Linear $\to$ GELU $\to$ Dropout $\to$ Linear) modulated by a sigmoid gate per latent dimension. The resulting $\mathbf{s}_t \in \mathbb{R}^{d_s}$ is the primary output of PRISM, directly forwarded to downstream models. For value-space supervision during training, auxiliary linear heads produce $\boldsymbol{\mu}_t = \mathbf{W}_\mu \mathbf{s}_t + \mathbf{b}_\mu$ and $\boldsymbol{\sigma}_t = \mathrm{Softplus}(\mathbf{W}_\sigma \mathbf{s}_t + \mathbf{b}_\sigma)$, with $\boldsymbol{\sigma}_t$ clipped to a positive range for numerical stability.

\begin{table*}[!t]
\centering
\setlength{\tabcolsep}{1mm}
{\small
\begin{tabular}{@{}lcccccccc@{}}
\toprule
\multirow{3}{*}{Methods} & \multicolumn{2}{c}{Human Activity} & \multicolumn{2}{c}{USHCN} & \multicolumn{2}{c}{PhysioNet'12} & \multicolumn{2}{c}{MIMIC-III} \\
 & \multicolumn{2}{c}{(3000ms $\to$ 1000ms)} & \multicolumn{2}{c}{(24months $\to$ 1month)} & \multicolumn{2}{c}{(24h $\to$ 24h)} & \multicolumn{2}{c}{(24h $\to$ 24h)} \\
\cmidrule(lr){2-9}
 & MSE $\times10^{-3}$ & MAE $\times10^{-2}$ & MSE $\times10^{-1}$ & MAE $\times10^{-1}$ & MSE $\times10^{-3}$ & MAE $\times10^{-2}$ & MSE $\times10^{-2}$ & MAE $\times10^{-2}$ \\
\midrule
iTransformer & 3.97\,$\pm$\,0.10 & 4.30\,$\pm$\,0.08 & 6.17\,$\pm$\,0.07 & 4.18\,$\pm$\,0.55 & 53.55\,$\pm$\,19.59 & 16.87\,$\pm$\,4.51 & 7.24\,$\pm$\,0.50 & 21.24\,$\pm$\,0.97 \\
ModernTCN & 3.99\,$\pm$\,0.05 & 4.32\,$\pm$\,0.04 & 5.83\,$\pm$\,0.13 & 3.58\,$\pm$\,0.09 & 28.99\,$\pm$\,11.06 & 5.94\,$\pm$\,0.20 & 10.07\,$\pm$\,9.79 & 10.76\,$\pm$\,1.10 \\
TimesNet & 3.79\,$\pm$\,0.05 & 4.28\,$\pm$\,0.04 & 5.62\,$\pm$\,0.12 & 3.56\,$\pm$\,0.12 & 9.30\,$\pm$\,0.70 & 5.50\,$\pm$\,0.34 & 2.34\,$\pm$\,0.54 & 8.09\,$\pm$\,0.10 \\
PatchTST & 5.21\,$\pm$\,0.33 & 5.10\,$\pm$\,0.20 & 5.88\,$\pm$\,0.10 & 3.66\,$\pm$\,0.13 & 25.56\,$\pm$\,4.42 & 10.90\,$\pm$\,1.08 & 7.24\,$\pm$\,0.65 & 19.80\,$\pm$\,0.87 \\
Pathformer & 3.40\,$\pm$\,0.16 & 3.65\,$\pm$\,0.08 & -- & -- & 6.75\,$\pm$\,0.41 & 4.61\,$\pm$\,0.20 & -- & -- \\
TimeMixer & 4.97\,$\pm$\,0.31 & 5.02\,$\pm$\,0.16 & 5.88\,$\pm$\,0.10 & 3.59\,$\pm$\,0.07 & 13.98\,$\pm$\,0.31 & 6.88\,$\pm$\,0.09 & 4.78\,$\pm$\,0.09 & 14.29\,$\pm$\,0.06 \\
MSGNet & 6.32\,$\pm$\,0.16 & 6.06\,$\pm$\,0.09 & 5.75\,$\pm$\,0.06 & 3.64\,$\pm$\,0.09 & 9.84\,$\pm$\,0.29 & 5.79\,$\pm$\,0.10 & 2.65\,$\pm$\,0.18 & 9.10\,$\pm$\,0.27 \\
MICN & 6.93\,$\pm$\,0.12 & 6.04\,$\pm$\,0.06 & 5.99\,$\pm$\,0.11 & 3.69\,$\pm$\,0.08 & 10.34\,$\pm$\,0.24 & 6.00\,$\pm$\,0.14 & 2.36\,$\pm$\,0.06 & 8.43\,$\pm$\,0.11 \\
Warpformer & 2.61\,$\pm$\,0.02 & 3.12\,$\pm$\,0.01 & 5.19\,$\pm$\,0.06 & 3.12\,$\pm$\,0.10 & 5.04\,$\pm$\,0.14 & 3.72\,$\pm$\,0.06 & 1.76\,$\pm$\,0.30 & 7.27\,$\pm$\,0.15 \\
Raindrop & 4.42\,$\pm$\,0.25 & 4.65\,$\pm$\,0.14 & 5.64\,$\pm$\,0.10 & 3.29\,$\pm$\,0.03 & 10.63\,$\pm$\,0.29 & 6.02\,$\pm$\,0.19 & 2.31\,$\pm$\,0.07 & 8.61\,$\pm$\,0.12 \\
GRU-D & 3.94\,$\pm$\,0.29 & 4.37\,$\pm$\,0.21 & 5.17\,$\pm$\,0.06 & 3.21\,$\pm$\,0.05 & 5.76\,$\pm$\,0.34 & 4.53\,$\pm$\,0.15 & 2.35\,$\pm$\,0.06 & 8.34\,$\pm$\,0.22 \\
tPatchGNN & 2.79\,$\pm$\,0.09 & 3.24\,$\pm$\,0.06 & 5.00\,$\pm$\,0.03 & 3.07\,$\pm$\,0.05 & 5.06\,$\pm$\,0.10 & 3.75\,$\pm$\,0.07 & 1.97\,$\pm$\,0.05 & 7.76\,$\pm$\,0.22 \\
GraFITi & 3.20\,$\pm$\,0.50 & 3.56\,$\pm$\,0.32 & 5.07\,$\pm$\,0.03 & 2.97\,$\pm$\,0.04 & 5.32\,$\pm$\,0.27 & 4.00\,$\pm$\,0.14 & 1.76\,$\pm$\,0.04 & 7.34\,$\pm$\,0.23 \\
CRU & 3.03\,$\pm$\,0.04 & 3.60\,$\pm$\,0.04 & 5.15\,$\pm$\,0.50 & 3.18\,$\pm$\,0.03 & 6.43\,$\pm$\,0.62 & 4.51\,$\pm$\,0.16 & 2.23\,$\pm$\,0.03 & 7.99\,$\pm$\,0.22 \\
mTAND & 3.14\,$\pm$\,0.09 & 3.71\,$\pm$\,0.06 & 5.03\,$\pm$\,0.05 & 3.00\,$\pm$\,0.06 & 6.18\,$\pm$\,0.31 & 4.44\,$\pm$\,0.19 & 2.15\,$\pm$\,0.05 & 8.00\,$\pm$\,0.06 \\
NeuralFlow & 4.29\,$\pm$\,0.63 & 4.61\,$\pm$\,0.43 & 5.41\,$\pm$\,0.05 & 3.35\,$\pm$\,0.06 & 7.68\,$\pm$\,0.37 & 4.84\,$\pm$\,0.19 & 2.34\,$\pm$\,0.05 & 8.09\,$\pm$\,0.09 \\
Latent-ODE & 3.32\,$\pm$\,0.10 & 3.91\,$\pm$\,0.08 & 5.16\,$\pm$\,0.04 & 3.21\,$\pm$\,0.07 & 6.85\,$\pm$\,0.28 & 4.77\,$\pm$\,0.17 & 2.11\,$\pm$\,0.15 & 7.76\,$\pm$\,0.08 \\
Hi-Patch & 2.57\,$\pm$\,0.02 & 3.11\,$\pm$\,0.03 & 4.94\,$\pm$\,0.05 & 2.96\,$\pm$\,0.04 & 4.86\,$\pm$\,0.03 & 3.62\,$\pm$\,0.07 & 1.75\,$\pm$\,0.26 & 7.24\,$\pm$\,0.18 \\
HyperIMTS & 2.49\,$\pm$\,0.15 & 3.08\,$\pm$\,0.11 & 4.96\,$\pm$\,0.07 & 3.03\,$\pm$\,0.10 & \underline{4.65\,$\pm$\,0.02} & \textbf{3.57\,$\pm$\,0.04} & 1.68\,$\pm$\,0.25 & 6.99\,$\pm$\,0.41 \\
VIMTS & 2.65\,$\pm$\,0.06 & 3.25\,$\pm$\,0.05 & \underline{4.86\,$\pm$\,0.02} & \underline{2.85\,$\pm$\,0.04} & 4.81\,$\pm$\,0.04 & \underline{3.60\,$\pm$\,0.08} & \underline{1.36\,$\pm$\,0.13} & \underline{6.01\,$\pm$\,0.15} \\
KAFNet & 2.54\,$\pm$\,0.07 & 3.13\,$\pm$\,0.08 & 4.98\,$\pm$\,0.08 & 3.06\,$\pm$\,0.12 & 5.88\,$\pm$\,0.30 & 4.55\,$\pm$\,0.21 & 1.59\,$\pm$\,0.08 & 6.73\,$\pm$\,0.08 \\
MM-ISTS & \underline{2.47\,$\pm$\,0.10} & \underline{3.05\,$\pm$\,0.11} & 5.10\,$\pm$\,0.15 & 3.10\,$\pm$\,0.16 & 4.98\,$\pm$\,0.09 & 3.88\,$\pm$\,0.12 & 1.63\,$\pm$\,0.20 & 6.84\,$\pm$\,0.24 \\
\midrule
\textbf{Ours} & \textbf{2.34\,$\pm$\,0.03} & \textbf{3.02\,$\pm$\,0.02} & \textbf{4.07\,$\pm$\,0.05} & \textbf{2.81\,$\pm$\,0.07} & \textbf{4.61\,$\pm$\,0.01} & \textbf{3.57\,$\pm$\,0.02} & \textbf{1.02\,$\pm$\,0.03} & \textbf{5.23\,$\pm$\,0.05} \\
\bottomrule
\end{tabular}}
\caption{Forecasting performance on four irregular time-series benchmarks (lower is better). Results are mean\,$\pm$\,std. ``--'' indicates numerical overflow. Best results (including ties) are \textbf{bold}; the next distinct best results are \underline{underlined}.}
\label{tab:main_results}
\end{table*}

\subsubsection{Optimization Objectives}

Let $\mathbf A$ denote reference availability and $\mathbf S$ the sampler keep-mask. Only observed reference entries are placed on the grid; $\mathbf O=\mathbf A\odot\mathbf S$ is the input mask and $\mathbf M=\mathbf A\odot(1-\mathbf S)=\mathbf A-\mathbf O$ the target mask. Natural missingness is never supervised. The objective is:
\begin{equation}
\mathcal{L}
= w_1 \mathcal{L}_{\mathrm{NLL}}
+ w_2 \mathcal{L}_{\mathrm{MAE}}
+ w_3 \mathcal{L}_{\Delta}
+ w_4 \mathcal{L}_{\mathrm{SWD}}
+ w_5 \mathcal{L}_{\mathrm{smooth}},
\end{equation}
where $\mathcal{L}_{\mathrm{NLL}}$ is a Gaussian negative log-likelihood providing distributional supervision, $\mathcal{L}_{\mathrm{MAE}}$ an absolute-error loss, $\mathcal{L}_\Delta$ a first-difference term matching local temporal dynamics, $\mathcal{L}_{\mathrm{SWD}}$ a dual-view latent consistency term, and $\mathcal{L}_{\mathrm{smooth}}$ a regularizer penalizing rapid latent-state fluctuations. Detailed formulations of all loss components are provided in Appendix~\ref{appendix:training_details}.

\section{Experiment}
\subsection{Experimental Details} 

\paragraph{Setup}
Experiments use an NVIDIA GeForce RTX 4090 and Crossformer \citep{zhang2023crossformer} as the default forecaster. Data are split first (patient-disjoint for clinical data); preprocessing and Stage I are fitted on training data only, separately per dataset. Validation is used for selection/early stopping; test data are held out. Forecast inputs are restricted to history. We follow Hi-Patch \citep{luo2025hipatch} for loss, windows and metrics.

\paragraph{Datasets}
We evaluate PRISM on four irregular time-series benchmarks: \textbf{Human Activity} \citep{anguita2013human} (biomechanics), \textbf{USHCN} \citep{menne2009ushcn} (climate), and \textbf{PhysioNet} \citep{silva2012predicting} and \textbf{MIMIC-III} \citep{johnson2016mimic} (healthcare), with missing rates of 75\%--96.72\%. Dataset details are provided in Appendix~\ref{appendix:datasets}.

\begin{table*}[!t]
\centering
\setlength{\tabcolsep}{1mm}
{\small
\begin{tabular}{@{}lcccccccc@{}}
\toprule
\multirow{3}{*}{Methods} & \multicolumn{2}{c}{Human Activity} & \multicolumn{2}{c}{USHCN} & \multicolumn{2}{c}{PhysioNet'12} & \multicolumn{2}{c}{MIMIC-III} \\
 & \multicolumn{2}{c}{(3000ms $\to$ 1000ms)} & \multicolumn{2}{c}{(24months $\to$ 1month)} & \multicolumn{2}{c}{(24h $\to$ 24h)} & \multicolumn{2}{c}{(24h $\to$ 24h)} \\
\cmidrule(lr){2-9}
 & MSE $\times10^{-3}$ & MAE $\times10^{-2}$ & MSE $\times10^{-1}$ & MAE $\times10^{-1}$ & MSE $\times10^{-3}$ & MAE $\times10^{-2}$ & MSE $\times10^{-2}$ & MAE $\times10^{-2}$ \\
\midrule
Zero & 3.66\,$\pm$\,0.09 & 4.14\,$\pm$\,0.09 & 4.24\,$\pm$\,0.04 & 3.19\,$\pm$\,0.09 & 6.63\,$\pm$\,0.05 & 4.50\,$\pm$\,0.02 & 1.20\,$\pm$\,0.01 & 5.80\,$\pm$\,0.01 \\
Median & 3.11\,$\pm$\,0.07 & 3.64\,$\pm$\,0.06 & 4.89\,$\pm$\,0.09 & 3.84\,$\pm$\,0.04 & 5.29\,$\pm$\,0.03 & 3.84\,$\pm$\,0.09 & 1.10\,$\pm$\,0.04 & 5.34\,$\pm$\,0.03 \\
Nearest & 2.99\,$\pm$\,0.02 & 3.54\,$\pm$\,0.02 & 4.22\,$\pm$\,0.10 & 3.15\,$\pm$\,0.08 & 5.50\,$\pm$\,0.06 & 3.92\,$\pm$\,0.03 & 1.12\,$\pm$\,0.05 & 5.41\,$\pm$\,0.04 \\
Linear & 3.03\,$\pm$\,0.02 & 3.57\,$\pm$\,0.13 & \underline{4.21\,$\pm$\,0.06} & 3.52\,$\pm$\,0.03 & 5.61\,$\pm$\,0.02 & 4.06\,$\pm$\,0.02 & 1.10\,$\pm$\,0.06 & 5.35\,$\pm$\,0.04 \\
Mean & 3.00\,$\pm$\,0.10 & 3.58\,$\pm$\,0.10 & 4.81\,$\pm$\,0.12 & 3.55\,$\pm$\,0.11 & 5.16\,$\pm$\,0.07 & 3.84\,$\pm$\,0.05 & 1.15\,$\pm$\,0.04 & 5.57\,$\pm$\,0.02 \\
T1 & \underline{2.41\,$\pm$\,0.08} & \underline{3.11\,$\pm$\,0.10} & 4.65\,$\pm$\,0.03 & \underline{3.07\,$\pm$\,0.08} & 4.82\,$\pm$\,0.02 & 3.61\,$\pm$\,0.01 & 1.09\,$\pm$\,0.07 & 5.30\,$\pm$\,0.06 \\
CSDI & 2.54\,$\pm$\,0.03 & 3.19\,$\pm$\,0.07 & 4.75\,$\pm$\,0.08 & 3.53\,$\pm$\,0.12 & \underline{4.77\,$\pm$\,0.02} & \underline{3.59\,$\pm$\,0.08} & \underline{1.05\,$\pm$\,0.03} & \underline{5.26\,$\pm$\,0.08} \\
SAITS & 2.49\,$\pm$\,0.06 & 3.15\,$\pm$\,0.05 & 4.72\,$\pm$\,0.05 & 3.25\,$\pm$\,0.06 & 7.72\,$\pm$\,0.04 & 3.62\,$\pm$\,0.08 & 1.08\,$\pm$\,0.07 & 5.29\,$\pm$\,0.05 \\
\midrule
\textbf{Ours} & \textbf{2.34\,$\pm$\,0.03} & \textbf{3.02\,$\pm$\,0.02} & \textbf{4.07\,$\pm$\,0.05} & \textbf{2.81\,$\pm$\,0.07} & \textbf{4.61\,$\pm$\,0.01} & \textbf{3.57\,$\pm$\,0.02} & \textbf{1.02\,$\pm$\,0.03} & \textbf{5.23\,$\pm$\,0.05} \\
\bottomrule
\end{tabular}}
\caption{Performance of different imputation methods with Crossformer as the downstream regular-grid model on four irregular time-series benchmarks. Best results are highlighted in \textbf{bold}, and the second-best results are \underline{underlined}.}
\label{tab:crossformer_results}
\end{table*}

\begin{table*}[!t]
\centering
\setlength{\tabcolsep}{1mm}
{\small
\begin{tabular}{@{}lcccccccc@{}}
\toprule
\multirow{3}{*}{Input Type} & \multicolumn{2}{c}{Human Activity} & \multicolumn{2}{c}{USHCN} & \multicolumn{2}{c}{PhysioNet'12} & \multicolumn{2}{c}{MIMIC-III} \\
 & \multicolumn{2}{c}{(3000ms $\to$ 1000ms)} & \multicolumn{2}{c}{(24months $\to$ 1month)} & \multicolumn{2}{c}{(24h $\to$ 24h)} & \multicolumn{2}{c}{(24h $\to$ 24h)} \\
\cmidrule(lr){2-9}
 & MSE $\times10^{-3}$ & MAE $\times10^{-2}$ & MSE $\times10^{-1}$ & MAE $\times10^{-1}$ & MSE $\times10^{-3}$ & MAE $\times10^{-2}$ & MSE $\times10^{-2}$ & MAE $\times10^{-2}$ \\
\midrule
\multicolumn{9}{c}{\textbf{iTransformer}} \\
Value-Space & 3.31$\pm$0.04 & 3.76$\pm$0.03 & 5.16$\pm$0.08 & 4.01$\pm$0.03 & 7.35$\pm$0.10 & 5.19$\pm$0.05 & 2.76$\pm$0.03 & 8.18$\pm$0.01 \\
\textbf{Latent-State} & \textbf{2.87$\pm$0.03} & \textbf{3.49$\pm$0.02} & \textbf{4.71$\pm$0.04} & \textbf{3.57$\pm$0.09} & \textbf{6.59$\pm$0.03} & \textbf{4.15$\pm$0.02} & \textbf{1.93$\pm$0.05} & \textbf{7.58$\pm$0.06} \\
\midrule
\multicolumn{9}{c}{\textbf{SAMformer}} \\
Value-Space & 5.17$\pm$0.02 & 5.57$\pm$0.10 & 4.42$\pm$0.05 & 3.58$\pm$0.02 & 6.02$\pm$0.07 & 3.94$\pm$0.05 & 1.08$\pm$0.04 & 5.29$\pm$0.07 \\
\textbf{Latent-State} & \textbf{2.38$\pm$0.05} & \textbf{3.28$\pm$0.05} & \textbf{4.15$\pm$0.10} & \textbf{3.31$\pm$0.06} & \textbf{5.28$\pm$0.05} & \textbf{3.87$\pm$0.03} & \textbf{1.07$\pm$0.02} & \textbf{5.26$\pm$0.03} \\
\midrule
\multicolumn{9}{c}{\textbf{Crossformer}} \\
Value-Space & 2.63$\pm$0.05 & 3.26$\pm$0.09 & 4.20$\pm$0.06 & 3.13$\pm$0.05 & 4.74$\pm$0.05 & 3.62$\pm$0.06 & 1.14$\pm$0.07 & 5.75$\pm$0.03 \\
\textbf{Latent-State} & \textbf{2.34$\pm$0.03} & \textbf{3.02$\pm$0.02} & \textbf{4.07$\pm$0.05} & \textbf{2.81$\pm$0.07} & \textbf{4.61$\pm$0.01} & \textbf{3.57$\pm$0.02} & \textbf{1.02$\pm$0.03} & \textbf{5.23$\pm$0.05} \\
\bottomrule
\end{tabular}}
\caption{Comparison of value-space and latent-state inputs across different downstream models. Best results are highlighted in \textbf{bold}.}
\label{tab:latent_vs_value}
\end{table*}

\paragraph{Baselines}
We compare against 22 forecasting baselines, including iTransformer \citep{DBLP:journals/corr/abs-2310-06625}, ModernTCN \citep{luo2024moderntcn}, TimesNet \citep{wu2023timesnet}, PatchTST \citep{nie2022patchtst}, Pathformer \citep{DBLP:journals/corr/abs-2402-05956}, TimeMixer \citep{wang2024timemixer}, MSGNet \citep{cai2024msgnet}, MICN \citep{wang2023micn}, Warpformer \citep{zhang2023warpformer}, RAINDROP \citep{zhang2022raindrop}, GRU-D \citep{che2018gru}, tPatchGNN \citep{zhang2024irregular}, GraFITi \citep{yalavarthi2024grafiti}, CRU \citep{schirmer2022modeling}, mTAND \citep{shukla2021mtand}, NeuralFlow \citep{bilovs2021neural}, Latent-ODE \citep{rubanova2019latent}, and Hi-Patch \citep{luo2025hipatch}. Recent baselines include HyperIMTS \citep{li2025hyperimts}, VIMTS \citep{hu2025vimts}, KAFNet \citep{zhou2026kafnet}, and MM-ISTS \citep{lei2026mmists}. Detailed descriptions of these baselines are provided in Appendix~\ref{appendix:baselines}.

\subsection{Main Results} 
\paragraph{Overall comparison (Table~\ref{tab:main_results})}
PRISM achieves the lowest MSE on all four benchmarks and the lowest MAE, tied with HyperIMTS on PhysioNet'12. Relative to the strongest competing MSE on each dataset, it reduces MSE by 5.3\%, 16.3\%, 0.9\%, and 25.0\% on Human Activity, USHCN, PhysioNet'12, and MIMIC-III, respectively. Original comparisons use five independent runs. Paired $t$-tests against HyperIMTS, VIMTS, T1, and CSDI are reported in Appendix~\ref{appendix:significance}.

\paragraph{Imputation method comparison (Table~\ref{tab:crossformer_results})}
With Crossformer as the downstream model, we compare PRISM against five simple imputation baselines (Zero, Median, Nearest, Linear, and Mean) and three neural methods: T1 \citep{park2026t1}, CSDI \citep{tashiro2021csdi}, and SAITS \citep{du2023saits}. PRISM achieves the lowest forecasting errors, reducing MSE by 2.9--12.5\% relative to the best neural imputation baseline on each dataset. On USHCN, Nearest (4.22) and Linear (4.21) outperform CSDI (4.75) and SAITS (4.72), illustrating that neural imputation does not necessarily yield better forecasts.

\paragraph{Value-space vs.\ latent-state (Table~\ref{tab:latent_vs_value})}
The same frozen imputer provides decoded means $\boldsymbol{\mu}_t$
or latent states $\mathbf{s}_t$. For iTransformer, SAMformer~\cite{ilbert2024samformer}, and Crossformer, latent
predictions are mapped to the original variable space via a
linear output projection. Detailed adaptation and training
settings are provided in Appendix~\ref{appendix:downstream_adaptation}.
Latent inputs improve performance across all four datasets
with each model, with the largest MSE reduction of 54.0\%
(SAMformer, Human Activity). These results highlight the benefit
of bypassing the potential information bottleneck in value space.

\begin{table}[!t]
\centering
{\small
\setlength{\tabcolsep}{1mm}
\begin{tabular}{@{}lcc@{}}
\toprule
Variant & MSE ($\times 10^{-3}$) $\downarrow$ & MAE ($\times 10^{-2}$) $\downarrow$ \\
\midrule
\textbf{PRISM (Full)} & \textbf{2.34\,$\pm$\,0.03} & \textbf{3.02\,$\pm$\,0.02} \\
\midrule
w/o Coarse Memory     & 2.51\,$\pm$\,0.08 & 3.19\,$\pm$\,0.07 \\
w/o Fine Memory       & 2.93\,$\pm$\,0.07 & 3.38\,$\pm$\,0.04 \\
w/o Scale Gate        & 2.45\,$\pm$\,0.02 & 3.11\,$\pm$\,0.05 \\
w/o Relative Time Bias & 2.49\,$\pm$\,0.05 & 3.18\,$\pm$\,0.10 \\
w/o Var Evidence Bias & 2.40\,$\pm$\,0.06 & 3.09\,$\pm$\,0.04 \\
w/o Top-K             & 2.37\,$\pm$\,0.04 & 3.05\,$\pm$\,0.03 \\
w/o Alignment         & 2.36\,$\pm$\,0.05 & 3.05\,$\pm$\,0.06 \\
\bottomrule
\end{tabular}}
\caption{Ablation analysis on Human Activity (3000ms $\to$ 1000ms) with Crossformer as the downstream model. Best results are highlighted in \textbf{bold}.}
\label{tab:ablation}
\end{table}

\subsection{Ablation Study}
We ablate PRISM on Human Activity (3000ms $\to$ 1000ms) with Crossformer, evaluating seven variants: (1) \textbf{w/o Fine Memory}; (2) \textbf{w/o Coarse Memory}; (3) \textbf{w/o Scale Gate}; (4) \textbf{w/o Relative Time Bias}; (5) \textbf{w/o Var Evidence Bias}; (6) \textbf{w/o Top-K}; (7) \textbf{w/o Alignment}. Results on additional datasets are provided in Appendix~\ref{appendix:ablation_imputation}.

As shown in Table~\ref{tab:ablation}, removing fine or coarse memory increases MSE by 25.2\% or 7.3\%, respectively, supporting their complementary roles. Removing the scale gate ($2.34 \to 2.45$), time bias ($2.34 \to 2.49$), or variable evidence bias ($2.34 \to 2.40$) also increases MSE. Full attention yields a small increase ($2.34 \to 2.37$), indicating that top-$K$ retains comparable accuracy while limiting attention to $K$ items. Removing alignment has a modest effect ($2.34 \to 2.36$).

\paragraph{Additional analysis.} Appendix~\ref{appendix:uncertainty} evaluates predicted uncertainty under increasing observation gaps; Appendix~\ref{appendix:limitations} discusses limitations.

\section{Conclusion}
In this paper, we proposed PRISM to address two key limitations of existing irregular time-series imputation pipelines. By replacing heuristic masking with a TPP-based sampler that learns structured observation patterns through variable-level conditional intensity functions and cross-variable interactions, PRISM aims to mitigate the distribution shift between training and inference. The multi-scale latent-state imputer, equipped with dual-scale evidence fusion and locality-aware cross-attention, aggregates irregularly distributed observations across varying temporal densities. Furthermore, the latent-state forwarding paradigm bypasses the potential $d \to V \to d$ information bottleneck introduced by conventional impute-then-forecast pipelines. Extensive experiments on four real-world datasets demonstrate that PRISM consistently outperforms the evaluated baselines on downstream forecasting tasks. We believe that explicitly modeling the observation process and directly forwarding latent representations offers a promising direction for bridging irregular and regular time-series analysis.

\section*{Acknowledgments}

This work was supported in part by the Science and Technology
Plan Project and the Undergraduate Teaching Reform Project
of Tianjin, China, under Grant Nos. 25ZXRGGX00260 and A251005505.

\begingroup
\setlength{\bibsep}{0pt}
\bibliography{references}
\endgroup

\clearpage
\appendix
\setcounter{secnumdepth}{2}
\input{supplementary}

\end{document}

%% file: supplementary.tex
\section*{Supplementary Material}
The appendices provide additional details and analyses supporting the main paper. We summarize the notation (Appendix~\ref{appendix:notation}), describe the four irregular time-series benchmarks (Appendix~\ref{appendix:datasets}), and introduce the 22 forecasting baselines (Appendix~\ref{appendix:baselines}). We examine the latent-state and value-space interfaces through t-SNE and temporal Linear CKA (Appendix~\ref{appendix:bottleneck}) and present an ablation analysis of the imputer's objectives on three additional datasets (Appendix~\ref{appendix:ablation_imputation}). We report the sampler discrimination results and visualize its learned observation process (Appendix~\ref{appendix:sampler_quality}), compare TPP-based training with heuristic masking (Appendix~\ref{appendix:training_paradigm}), and describe the autoregressive sampling procedure (Appendix~\ref{appendix:sampling}). We also present the paired $t$-test results (Appendix~\ref{appendix:significance}), optimization objectives (Appendix~\ref{appendix:training_details}), implementation details and hyperparameters (Appendix~\ref{appendix:hyperparameters}), downstream adaptation (Appendix~\ref{appendix:downstream_adaptation}), uncertainty estimation (Appendix~\ref{appendix:uncertainty}), and limitations (Appendix~\ref{appendix:limitations}).

\section{Notation}
\label{appendix:notation}

For ease of reference, Tables~\ref{tab:notation} and~\ref{tab:notation_continued} summarize the main symbols by module. We distinguish the encoder dimension $d$ from the output dimension $d_s$ (both 128 in our experiments), and the observation duration $T_{\mathrm{obs}}$ from the grid length $T$. The reference mask $\mathbf{A}_{t,j}$ in the loss is distinct from the sampler's influence matrix $\mathbf{A}$.

\begin{table*}[!t]
\centering
\parbox[t]{0.485\textwidth}{
\centering
{\small\setlength{\tabcolsep}{1mm}
\begin{tabular}[t]{@{}p{0.37\linewidth}>{\raggedright\arraybackslash}p{0.59\linewidth}@{}}
\toprule
\textbf{Symbol} & \textbf{Description} \\
\midrule
\multicolumn{2}{l}{\textit{Preliminaries}} \\
$V$ & Number of variables \\
$L$ & Number of irregular observation events \\
$T$ & Number of regular grid steps \\
$T_{\mathrm{obs}}$ & Observation-window duration \\
$d$ & Encoder / decoder hidden dimension \\
$d_s$ & Latent state dimension \\
$\mathcal{E}=\{(t_l,\mathbf{v}_l,\mathbf{m}_l)\}$ & Irregular event sequence \\
$t_l$ & Timestamp of the $l$-th event \\
$\mathbf{v}_l\in\mathbb{R}^V$ & Observation vector of event $l$ \\
$\mathbf{m}_l\in\{0,1\}^V$ & Variable-level observation mask \\
$m_l^{(j)}$ & Mask entry for variable $j$ at event $l$ \\
$\tilde{\mathbf{v}}_l$ & Masked observation (missing filled by $\boldsymbol{\phi}$) \\
$\boldsymbol{\phi}\in\mathbb{R}^V$ & Learnable missing token \\
$\mathbf{X}\in\mathbb{R}^{T\times V}$ & Regular-grid multivariate series \\
$\boldsymbol{\tau}=[\tau_1,\ldots,\tau_T]$ & Regular time grid, spacing $\Delta$ \\
$\hat{\mathbf{X}}\in\mathbb{R}^{T\times V}$ & Value-space imputation output \\
$\hat{\mathbf{H}}\in\mathbb{R}^{T\times d_s}$ & Latent-state imputation output \\
\midrule
\multicolumn{2}{l}{\textit{Stage I: TPP-based sampler}} \\
$\mathcal{H}_t$ & Event history before time $t$ \\
$\mathbf{h}$ & History encoding of recent event \\
$\Delta t = t - t_{\mathrm{last}}$ & Elapsed time since last event \\
$\tilde{\lambda}^{(j)}(t\mid\mathcal{H}_t)$ & Raw intensity score of variable $j$ \\
$b_j, a_j$ & Base amplitude and decay rate \\
$f_j$ & Neural intensity term (per-variable MLP) \\
$c^{(j)}$ & Cross-variable intensity term \\
$\mathbf{e}_i$ & Embedding of variable $i$ \\
$\mathbf{h}^{(i)}=\mathbf{h}+\eta\mathbf{e}_i$ & Variable-specific history encoding \\
$g(\mathbf{h})$ & History-dependent gate scalar \\
$\mathbf{A}\in\mathbb{R}^{V\times V}$ & Cross-variable influence matrix \\
$\psi$ & Shared interaction MLP \\
$r_j=\exp(\tilde r_j)$ & Positive per-variable rate multiplier \\
$\lambda^{(j)}$ & Positive effective conditional intensity \\
$\epsilon$ & Positive intensity stabilizer \\
$\mathcal{L}_{\mathrm{TPP}}$ & Variable-wise composite log-likelihood \\
$p_j(\tau_i)$ & Grid-step observation probability \\
$\gamma_j$ & Gap-regularization coefficient \\
\bottomrule
\end{tabular}}
\caption{Summary of notation used throughout the paper.}
\label{tab:notation}
}
\hfill
\parbox[t]{0.485\textwidth}{
\centering
{\small\setlength{\tabcolsep}{1mm}
\begin{tabular}[t]{@{}p{0.37\linewidth}>{\raggedright\arraybackslash}p{0.59\linewidth}@{}}
\toprule
\textbf{Symbol} & \textbf{Description} \\
\midrule
\multicolumn{2}{l}{\textit{Stage II: multi-scale imputer}} \\
$\mathbf{H}^{\mathrm{ev}}\in\mathbb{R}^{L\times d}$ & Event-level hidden states \\
$\mathbf{h}_l^{\mathrm{ev}}$ & Hidden state of event $l$ \\
$\mathbf{z}_l\in\mathbb{R}^d$ & Variable evidence feature \\
$\mathcal{B}_k(t)$ & Causal event prefix of bin $k$ at query $\tau_t$ \\
$\Delta_{\mathrm{bin}}$ & Coarse-memory bin width \\
$\mathbf{h}_{k,t}^{\mathrm{coarse}}$ & Coarse hidden state \\
$\kappa_{k,t}$ & Latest pooled event timestamp \\
$\mathbf{z}_{k,t}^{\mathrm{coarse}}$ & Coarse variable evidence \\
$\mathbf{q}_t^{(n)}$ & Grid query at decoder block $n$ \\
$N_{\mathrm{dec}}$ & Number of decoder blocks \\
$\mathcal{N}_K(t)$ & Local top-$K$ causal neighborhood \\
$K$ & Number of attended memory items \\
$\kappa_i$ & Timestamp of memory item $i$ \\
$\Delta_{ti}=\tau_t-\kappa_i$ & Query-key temporal distance \\
$H$ & Number of attention heads \\
$\mathbf{q}_{t,h},\mathbf{k}_{i,h},\mathbf{v}_{i,h}$ & Per-head query, key, value \\
$b_{\mathrm{time}}^{(h)}$ & Relative-time bias \\
$b_{\mathrm{var}}^{(h)}$ & Variable-evidence bias \\
$B_{\mathrm{time}}$ & Number of logarithmic time buckets \\
$\mathbf{o}_{t,\mathrm{fine}}^{(n)},\mathbf{o}_{t,\mathrm{coarse}}^{(n)}$ & Scale-specific attention outputs \\
$\mathbf{g}_t^{(n)}$ & Fine/coarse scale-gate weights \\
$\mathbf{o}_t^{(n)}$ & Fused dual-scale output \\
$\mathbf{s}_t\in\mathbb{R}^{d_s}$ & Final latent state (PRISM output) \\
$\delta(\cdot)$ & Nonlinear residual alignment path \\
$\boldsymbol{\mu}_t,\boldsymbol{\sigma}_t$ & Decoded Gaussian parameters \\
\midrule
\multicolumn{2}{l}{\textit{Training and Optimization objectives}} \\
$\mathbf{A}_{t,j}$ & Reference-value availability indicator \\
$\mathbf{S}_{t,j}$ & Sampler keep-mask indicator \\
$\mathbf{O}_{t,j},\mathbf{M}_{t,j}$ & Input observation / target indicator \\
$\mathcal{M},\mathcal{M}_{\Delta}$ & Valid reconstruction / difference targets \\
$w_1,\ldots,w_5$ & Loss-term weights \\
$\mathcal{L}_{\mathrm{NLL}}$ & Gaussian negative log-likelihood \\
$\mathcal{L}_{\mathrm{MAE}}$ & Mean absolute error \\
$\mathcal{L}_{\Delta}$ & First-difference consistency \\
$\mathcal{L}_{\mathrm{SWD}}$ & Dual-view state consistency \\
$\mathcal{L}_{\mathrm{smooth}}$ & Latent smoothness regularizer \\
$\mathbf{S}_1,\mathbf{S}_2\in\mathbb{R}^{N\times d_s}$ & Latent-state matrices of two views \\
$N$ & Number of latent states in SWD \\
$\boldsymbol{\theta}_p$ & Random unit projection direction \\
$P$ & Number of SWD projections \\
\bottomrule
\end{tabular}}
\caption{Summary of notation used throughout the paper (continued).}
\label{tab:notation_continued}
}
\end{table*}

\section{Dataset Details}
\label{appendix:datasets}

We evaluate PRISM on four widely-used irregular time-series benchmarks spanning biomechanics, climate science, and clinical healthcare. Table~\ref{tab:datasets} summarizes their key statistics, and we describe each dataset below.

\begin{table}[!t]
\centering
{\small
\setlength{\tabcolsep}{1mm}
\begin{tabular}{lrrrr}
\toprule
\textbf{Dataset} & \shortstack{\textbf{\#}\\\textbf{Samples}} &
\shortstack{\textbf{\#}\\\textbf{Variables}} &
\shortstack{\textbf{Max}\\\textbf{Length}} &
\shortstack{\textbf{Missing}\\\textbf{Rate}} \\
\midrule
Human Activity & 1,359 & 12 & 131 & 75.0\% \\
USHCN & 1,114 & 5 & 337 & 77.98\% \\
PhysioNet'12 & 11,981 & 36 & 47 & 85.74\% \\
MIMIC-III & 21,250 & 96 & 96 & 96.72\% \\
\bottomrule
\end{tabular}}
\caption{Summary of four irregular time-series datasets.}
\label{tab:datasets}
\end{table}

\paragraph{Human Activity.}
The Human Activity benchmark contains location measurements of five individuals performing daily activities, recorded by four body-worn sensors at the belt, chest, and ankles. Each sensor contributes three spatial coordinates, yielding 12 variables. The benchmark sequences have a reported missing rate of 75.0\% and a maximum length of 131.

\paragraph{USHCN.}
The United States Historical Climatology Network (USHCN) benchmark contains meteorological records from weather stations. We use five variables: precipitation, snowfall, snow depth, minimum temperature, and maximum temperature. The reported missing rate is 77.98\%, and the maximum sequence length is 337.

\paragraph{PhysioNet'12.}
The PhysioNet Challenge 2012 benchmark contains intensive care unit (ICU) records from the first 48 hours of admission. The benchmark uses 36 physiological variables, including vital signs and laboratory measurements. Its reported missing rate is 85.74\%.

\paragraph{MIMIC-III.}
The Medical Information Mart for Intensive Care III (MIMIC-III) benchmark is derived from de-identified ICU patient records. The benchmark uses 96 variables and has a reported missing rate of 96.72\%, the highest among the four datasets.

\paragraph{Summary.}
The four benchmarks cover different sequence lengths, variable counts, and missing rates, as summarized in Table~\ref{tab:datasets}. They provide evaluation settings with heterogeneous observation patterns.

\section{Baseline Details}
\label{appendix:baselines}

We compare PRISM against 22 baselines, which fall into two categories: general-purpose regular-grid forecasters and models specifically designed for irregular time series. For the former, following \citet{luo2025hipatch}, we impute irregular inputs onto a regular grid using linear interpolation before forecasting; the latter operate on irregular observations directly.

\paragraph{Regular-grid forecasters.}
These regular-grid implementations serve as general multivariate time-series forecasting baselines.
\begin{itemize}
\item \textbf{iTransformer} \citep{DBLP:journals/corr/abs-2310-06625} inverts the conventional Transformer by treating each variable as a token, applying attention across variables to capture multivariate correlations.

\item \textbf{ModernTCN} \citep{luo2024moderntcn} revisits convolutional architectures with large effective receptive fields to capture temporal dependencies in multivariate time series.

\item \textbf{TimesNet} \citep{wu2023timesnet} transforms 1D series into 2D tensors to jointly model intra- and inter-period variations via a parameter-efficient inception block.

\item \textbf{PatchTST} \citep{nie2022patchtst} segments series into subseries-level patches and adopts a channel-independent Transformer for long-term forecasting.

\item \textbf{Pathformer} \citep{DBLP:journals/corr/abs-2402-05956} employs multi-scale Transformers with adaptive pathways that dynamically route inputs through different temporal resolutions.

\item \textbf{TimeMixer} \citep{wang2024timemixer} uses a fully MLP-based architecture with decomposable multiscale mixing to capture patterns at different scales.

\item \textbf{MSGNet} \citep{cai2024msgnet} leverages frequency-domain analysis and adaptive graph convolution to model inter-series correlations across multiple time scales.

\item \textbf{MICN} \citep{wang2023micn} combines local and global context modeling through multi-scale isometric convolutions with linear complexity.
\end{itemize}

\paragraph{Irregular time-series models.}
These methods are designed to handle non-uniform sampling and missingness without requiring externally imputed regular-grid inputs.
\begin{itemize}
\item \textbf{Warpformer} \citep{zhang2023warpformer} introduces a warping module and multi-scale attention to align and process irregularly sampled sequences.

\item \textbf{RAINDROP} \citep{zhang2022raindrop} models irregular sequences as separate sensor graphs and learns inter-sensor dependencies via graph neural networks.

\item \textbf{GRU-D} \citep{che2018gru} augments a gated recurrent unit with learnable decay mechanisms that exploit informative missingness patterns.

\item \textbf{tPatchGNN} \citep{zhang2024irregular} transforms irregular series into transformable patches and applies a time-adaptive graph neural network for forecasting.

\item \textbf{GraFITi} \citep{yalavarthi2024grafiti} reformulates irregular time-series forecasting as a sparse graph completion problem using graph attention networks.

\item \textbf{CRU} \citep{schirmer2022modeling} employs a continuous recurrent unit based on a linear stochastic differential equation to model continuous-time latent dynamics.

\item \textbf{mTAND} \citep{shukla2021mtand} uses a multi-time attention mechanism to embed continuous timestamps and interpolate against a set of learned reference points.

\item \textbf{NeuralFlow} \citep{bilovs2021neural} directly parameterizes the solution curves of ODEs with neural networks, avoiding costly numerical integration.

\item \textbf{Latent-ODE} \citep{rubanova2019latent} models continuous-time latent dynamics with neural ordinary differential equations coupled with an ODE-RNN encoder.

\item \textbf{Hi-Patch} \citep{luo2025hipatch} builds a hierarchical patch-based graph neural network to capture multi-scale temporal and cross-variable dependencies in irregular multivariate series.

\item \textbf{HyperIMTS} \citep{li2025hyperimts} represents irregular observations as hypergraph nodes connected by temporal and variable hyperedges, employing irregularity-aware message passing to capture temporal and cross-variable dependencies.

\item \textbf{VIMTS} \citep{hu2025vimts} adapts visual masked autoencoders to irregular multivariate time series through time--channel patch construction, cross-channel patch reconstruction, and coarse-to-fine forecasting.

\item \textbf{KAFNet} \citep{zhou2026kafnet} combines canonical pre-alignment, pre-convolution, temporal kernel aggregation, and frequency linear attention to model intra-series irregularity and inter-series correlations.

\item \textbf{MM-ISTS} \citep{lei2026mmists} integrates irregular time-series encoding with multimodal vision--text large language models, using cross-modal feature extraction and modality-aware gating to capture complementary temporal and semantic information.
\end{itemize}

\section{Empirical Analysis of the Value-Space Interface}
\label{appendix:bottleneck}

\begin{figure*}[!t]
\centering
\includegraphics[width=\textwidth]{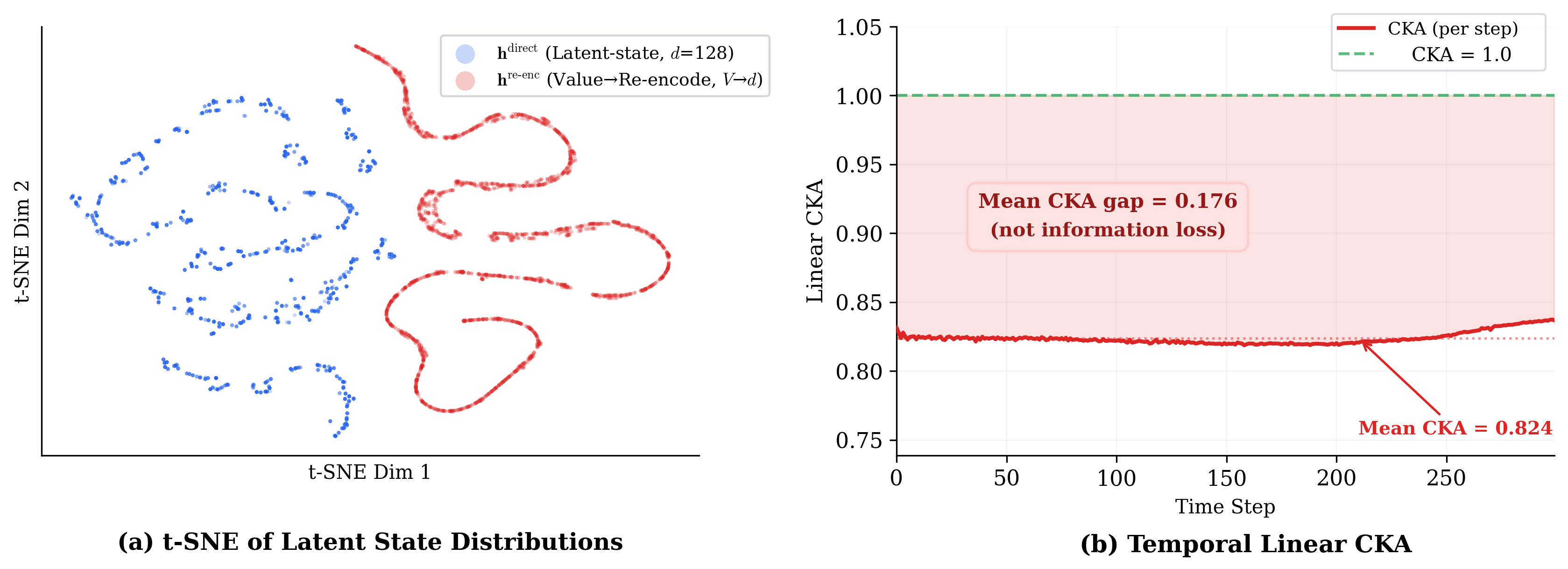}
\caption{Empirical analysis of the value-space interface on Human Activity ($V\!=\!12$, $d\!=\!128$).
(a) t-SNE visualization of direct latent states (blue) and re-encoded representations (red).
(b) Temporal Linear CKA between the two representation sets, with a reported mean similarity of 0.824.}
\label{fig:bottleneck}
\end{figure*}

We empirically examine whether the conventional decode-then-re-encode pipeline preserves the representation structure learned by the imputer. Specifically, we compare two pathways originating from the same imputer encoder:

\begin{itemize}
\item \textbf{Path 1 (Latent-state forwarding):} Irregular events $\to$ Encoder $\to$ Decoder $\to$ Alignment $\to$ $\mathbf{h}^{\mathrm{direct}} \in \mathbb{R}^{d}$. The latent state is forwarded directly without an intermediate projection to the value space.

\item \textbf{Path 2 (Decode-then-re-encode):} Irregular events $\to$ Encoder $\to$ Decoder $\to$ Alignment $\to$ $\boldsymbol{\mu} \in \mathbb{R}^{V}$ $\to$ Re-Encoder $\to$ $\mathbf{h}^{\mathrm{re}} \in \mathbb{R}^{d}$. The representation is first projected to the $V$-dimensional value space ($V \ll d$) and then mapped back to a $d$-dimensional representation by a downstream encoder.
\end{itemize}

On Human Activity ($V\!=\!12$, $d\!=\!128$), the two pathways share the same imputer encoder-decoder backbone. The direct pathway forwards the latent state, whereas the value-space pathway maps the decoded mean to a new representation using a three-layer causal Transformer trained with reconstruction and next-step prediction objectives. The comparison is specific to these two evaluated pathways.

\paragraph{Qualitative analysis: t-SNE.}
Figure~\ref{fig:bottleneck}(a) shows different patterns for the two representation sets in the t-SNE embedding. This visualization illustrates representational differences but does not quantify distances in the original high-dimensional space or establish loss of task-relevant information.
\paragraph{Quantitative analysis: Temporal Linear CKA.}
Figure~\ref{fig:bottleneck}(b) reports Linear CKA (Centered Kernel Alignment) between $\mathbf{h}^{\mathrm{direct}}$ and $\mathbf{h}^{\mathrm{re}}$ at each time step. The mean similarity is 0.824. A value below 1 indicates imperfect alignment under this measure. The difference $1-\mathrm{CKA}$ measures representational dissimilarity, not the fraction of information lost.

\paragraph{Implications.}
The linear mean-decoding head maps a $d=128$ dimensional latent state to a $V=12$ dimensional value representation. Its rank is at most $V$, so it cannot be injective on the full latent space. This establishes a potential bottleneck at the projection, not necessarily a loss of task-relevant information on the learned data manifold. Together with the downstream comparisons in the main paper, the reported analyses motivate direct latent-state forwarding.

\section{Ablation Study on Imputation Quality}
\label{appendix:ablation_imputation}

\begin{table*}[!t]
\centering
\setlength{\tabcolsep}{1mm}
{\small
\begin{tabular}{l|ccc|ccc|ccc}
\toprule
\multirow{2}{*}{Variant} & \multicolumn{3}{c|}{ETTm1} & \multicolumn{3}{c|}{ETTh1} & \multicolumn{3}{c}{Weather} \\
& NLL $\downarrow$ & Delta $\downarrow$ & Smooth $\downarrow$ & NLL $\downarrow$ & Delta $\downarrow$ & Smooth $\downarrow$ & NLL $\downarrow$ & Delta $\downarrow$ & Smooth $\downarrow$ \\
\midrule
\textbf{PRISM (Full)} & \textbf{0.015} & \textbf{0.446} & \textbf{0.059} & \textbf{0.827} & \textbf{0.525} & \textbf{0.071} & \textbf{1.576} & \textbf{1.213} & \textbf{0.108} \\
\midrule
w/o Coarse Memory     & 0.088 & 0.457 & 0.070 & 0.974 & 0.643 & 0.132 & 2.012 & 1.797 & 0.475 \\
w/o Fine Memory       & 0.306 & 0.533 & 0.072 & 1.012 & 0.728 & 0.418 & 2.545 & 2.375 & 0.716 \\
w/o Scale Gate        & 0.064 & 0.454 & 0.060 & 0.952 & 0.614 & 0.114 & 1.852 & 1.593 & 0.336 \\
w/o Relative Time Bias & 0.077 & 0.454 & 0.063 & 0.956 & 0.628 & 0.120 & 1.969 & 1.602 & 0.391 \\
w/o Var Evidence Bias & 0.039 & 0.448 & 0.061 & 0.917 & 0.581 & 0.103 & 1.738 & 1.420 & 0.140 \\
w/o Top-K             & 0.035 & 0.474 & 0.062 & 0.893 & 0.579 & 0.097 & 1.731 & 1.417 & 0.131 \\
w/o Alignment         & 0.017 & 0.449 & 0.063 & 0.859 & 0.526 & 0.076 & 1.590 & 1.260 & 0.118 \\
\bottomrule
\end{tabular}}
\caption{Component ablation on ETTm1, ETTh1, and Weather using the reported imputer objectives. Lower is better for each metric. Best results are in \textbf{bold}.}
\label{tab:ablation_imputation}
\end{table*}

The main paper evaluates component contributions through downstream forecasting. Here we examine the imputer's intrinsic objectives on ETTm1, ETTh1, and Weather using negative log-likelihood (NLL), first-difference discrepancy (Delta), and latent-state smoothness (Smooth). These quantities characterize the reported distributional and temporal objectives; they are not direct measures of predictive calibration or downstream forecasting accuracy.

Table~\ref{tab:ablation_imputation} shows that removing fine-grained memory produces the largest increase in NLL, Delta, and Smooth on all three datasets. Removing coarse-grained memory also increases these quantities, particularly on Weather, where NLL rises from 1.576 to 2.012 and Delta from 1.213 to 1.797. Removing the scale gate, relative-time bias, variable-evidence bias, or Top-$K$ selection increases the reported NLL and Delta on all three datasets. Removing the alignment module yields the smallest NLL increase in each dataset. These numerical comparisons support the contribution of the components under the evaluated objectives.

\section{Validation of Sampler Generation Quality}
\label{appendix:sampler_quality}

\begin{figure*}[!t]
    \centering
    \begin{tabular}{@{}c@{\hspace{1em}}c@{}}
        \includegraphics[height=0.39\textwidth]{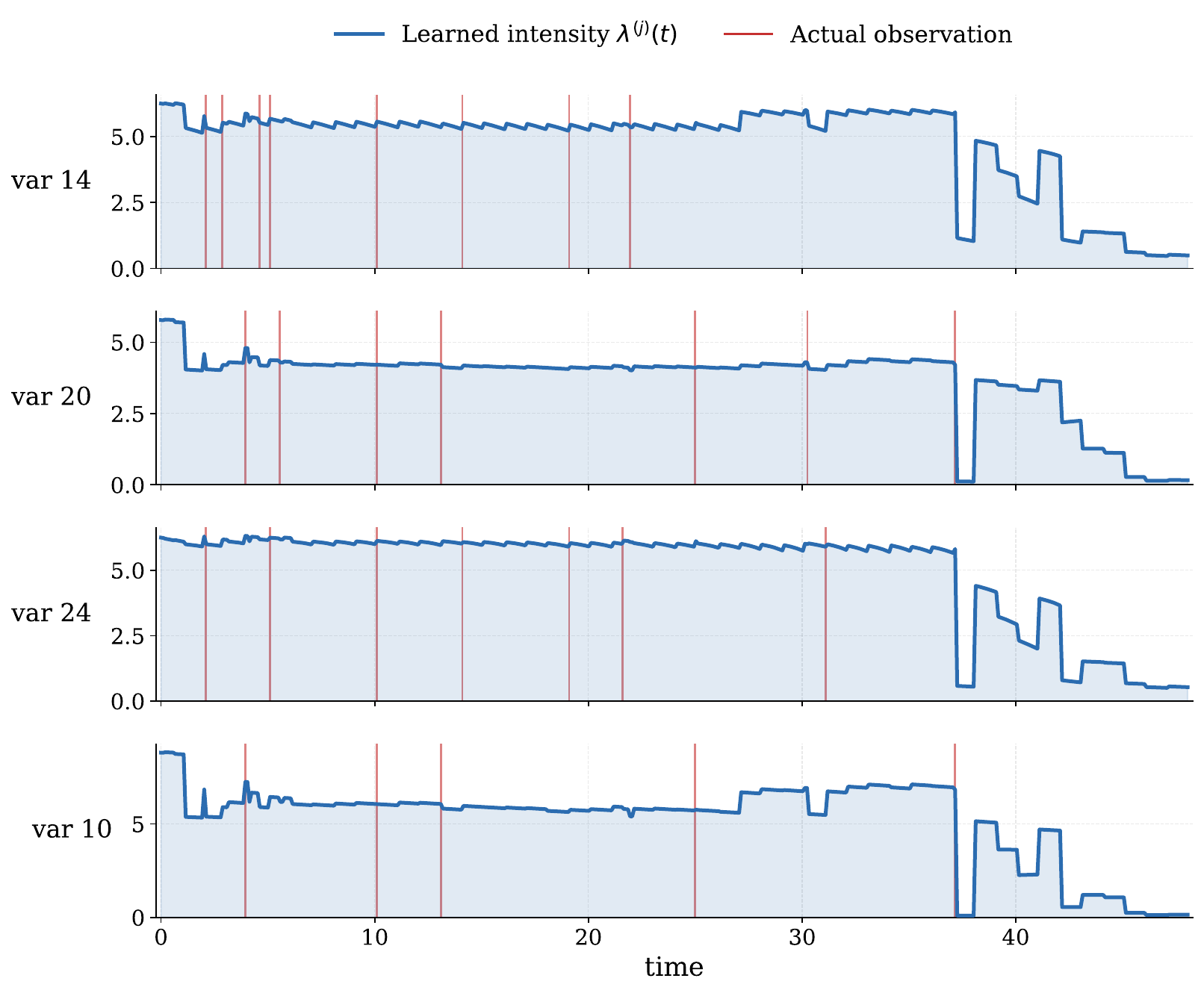} &
        \includegraphics[height=0.39\textwidth]{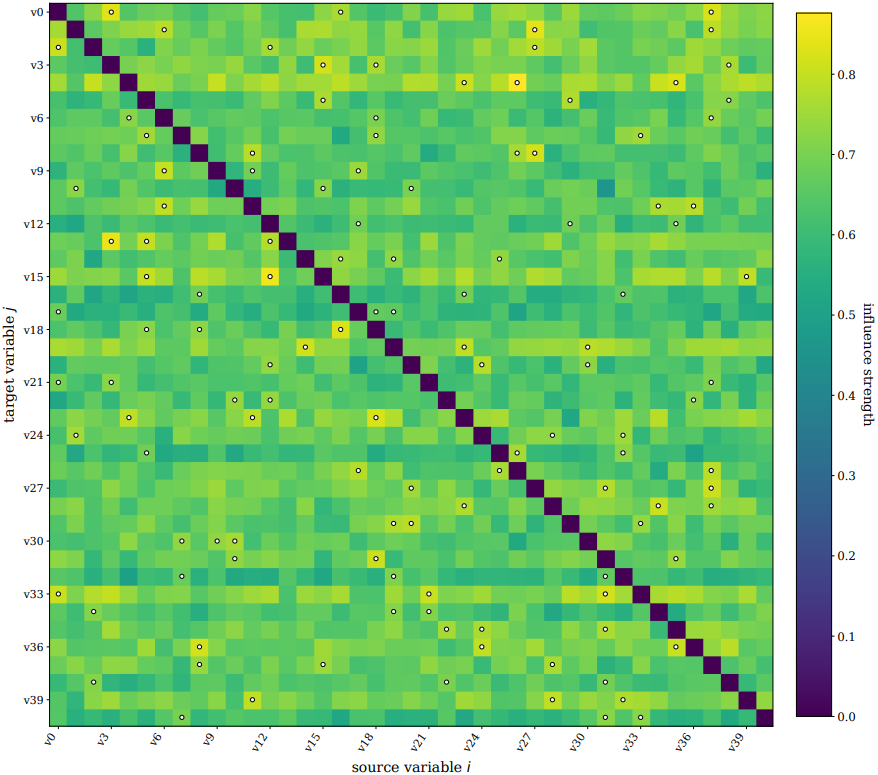} \\
        \small\textbf{(a)} & \small\textbf{(b)}
    \end{tabular}
    \caption{(a) Learned conditional intensity curves (blue) for four
        variables in a \textsc{PhysioNet'12} sequence, together with
        observed event timestamps (red).
        (b) Learned cross-variable interaction weights
        $\mathrm{softplus}(A_{ji})$ (unnormalized; diagonal masked).
        Row $j$ corresponds to target variable $j$ and column $i$
        to source variable $i$; white dots mark the three largest
        source weights per row.}
    \label{fig:sampler_qualitative}
\end{figure*}

We assess the generation quality of our TPP-based sampler through
discriminative evaluation and qualitative visualization.
The former evaluates the distinguishability between source and
generated irregular sequences, while the latter provides insights
into the learned observation process and the resulting temporal
patterns.

\paragraph{Discrimination protocol.}
We construct 200 three-variable irregular time series with
non-uniform observation intervals, correlated temporal signals,
additive noise, and randomly masked observations.
Each sampling method is configured to generate an equally sized
collection of irregular sequences.
We employ an LSTM-based binary classifier that takes inter-event
time intervals and multivariate values as inputs, capturing
sequential dependencies in both observation timing and signal
dynamics.
The combined dataset is randomly divided into training (80\%)
and held-out test (20\%) sets.
The discriminator is trained from scratch for 50 epochs with
binary cross-entropy loss using Adam, a learning rate of $10^{-4}$,
and a batch size of 32.
An accuracy closer to the nominal chance level of 50\% indicates
lower distinguishability under the evaluated classifier.

\paragraph{Baselines.}
We compare the TPP-based sampler with eight alternative sampling
strategies:
(1)~\textit{Random}, randomly generated irregular sequences;
(2)~\textit{Statistics}, marginal statistical matching;
(3)~\textit{Poisson Process}, a homogeneous Poisson process
with a fitted rate;
(4)~\textit{Autoregressive}, per-variable linear autoregression;
(5)~\textit{HMM}, hidden-state-dependent temporal sampling;
(6)~\textit{KDE}, kernel density estimation of inter-event intervals;
(7)~\textit{VAR}, vector autoregression with linear cross-variable
dependencies; and
(8)~\textit{THP}, a Transformer-based neural point process.
These alternatives differ in their modeling of temporal dynamics
and cross-variable dependencies.

\begin{table}[!t]
\centering
\setlength{\tabcolsep}{6pt}
{\small
\begin{tabular}{lc}
\toprule
\textbf{Sampling Method} & \textbf{Disc. Accuracy (\%)} \\
\midrule
Random & 97.50 \\
Autoregressive & 96.70 \\
KDE & 92.50 \\
Poisson Process & 91.25 \\
VAR & 83.75 \\
HMM & 73.50 \\
Statistics & 63.80 \\
THP-style neural TPP & 52.50 \\
\midrule
\textbf{Ours (TPP Sampler)} & \textbf{48.75} \\
\bottomrule
\end{tabular}}
\caption{Held-out discriminator accuracy (\%) for constructed
source and generated irregular sequences. Values closer to 50\%
indicate lower distinguishability under the tested discriminator.}
\label{tab:sampler_quality}
\end{table}

\paragraph{Results.}
Table~\ref{tab:sampler_quality} reports the discriminator accuracy
for each sampling method.
Our TPP sampler achieves 48.75\%, only 1.25 percentage points
from the nominal chance level, yielding the lowest deviation
among all evaluated methods.
It also compares favorably with the THP-style neural TPP baseline
(52.50\%).
These results demonstrate the limited distinguishability of
TPP-generated sequences under the evaluated discriminator.

\paragraph{Qualitative characterization of the learned observation process.}
To complement the discriminative evaluation, we visualize the
learned conditional intensities, cross-variable interaction weights,
and generated irregular sequences.

Figure~\ref{fig:sampler_qualitative}(a) presents the conditional
intensity curves for four variables in a \textsc{PhysioNet'12}
sequence, together with their observed event timestamps.
The time-varying intensities illustrate the sampler's ability
to represent history-dependent observation processes.
Figure~\ref{fig:sampler_qualitative}(b) further reveals non-uniform
interaction weights across source--target variable pairs,
highlighting differentiated cross-variable interactions.

\begin{figure*}[!t]
    \centering
    \begin{tabular}{@{}c@{\hspace{0.02\textwidth}}c@{}}
        \includegraphics[width=0.48\textwidth]{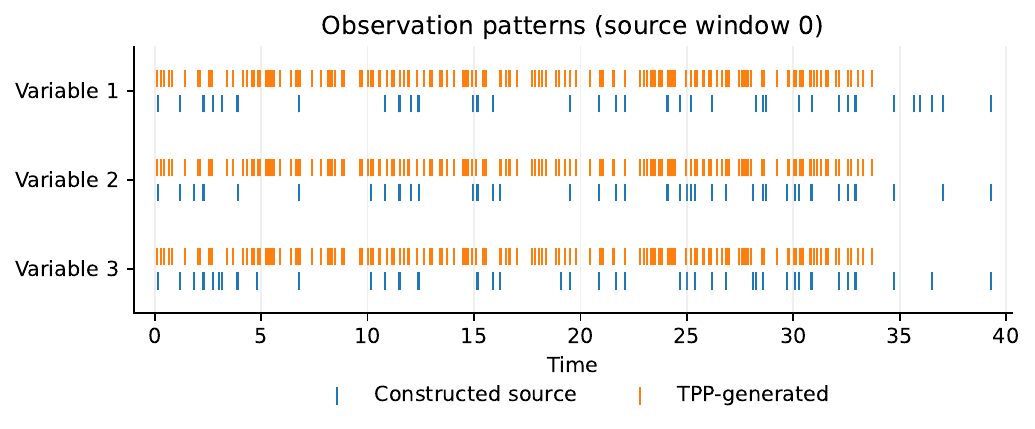} &
        \includegraphics[width=0.48\textwidth]{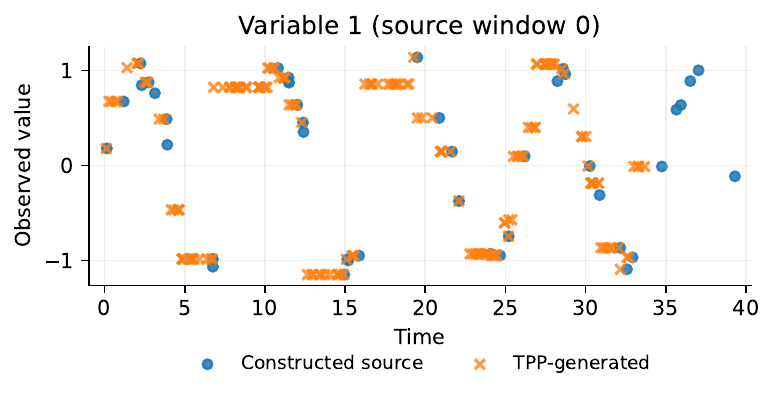} \\
        \small\textbf{(a)} & \small\textbf{(b)} \\[4pt]
        \includegraphics[width=0.48\textwidth]{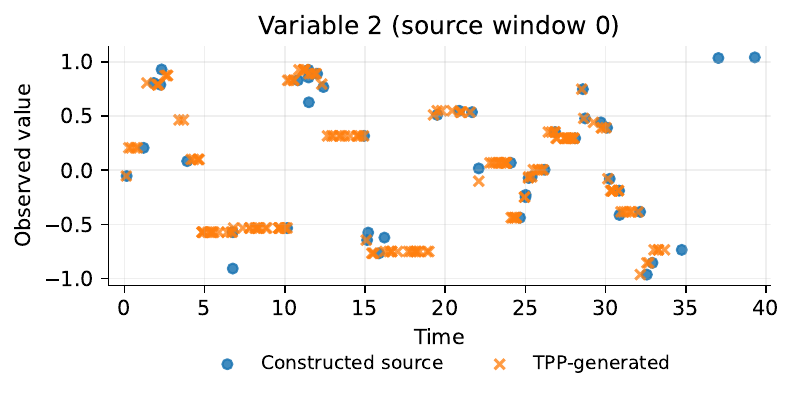} &
        \includegraphics[width=0.48\textwidth]{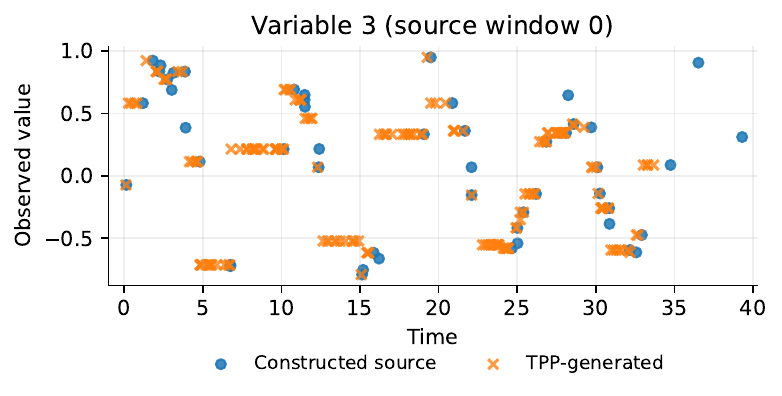} \\
        \small\textbf{(c)} & \small\textbf{(d)}
    \end{tabular}
    \caption{Visualization of a constructed synthetic irregular
        time series and its TPP-generated counterpart.
        (a) Observation patterns across three variables.
        (b)--(d) Observed values and corresponding timestamps
        for the three variables, respectively.
        Blue denotes source observations and orange denotes
        TPP-generated observations.}
    \label{fig:sampler_sequences}
\end{figure*}

\paragraph{Visualization of generated irregular sequences.}
Figure~\ref{fig:sampler_sequences} provides a direct comparison
between a constructed irregular sequence from the discriminative
experiment and its TPP-generated counterpart.
Across all three variables, the generated observations retain
the major temporal variations of the source signals while
exhibiting irregular observation intervals.
The visual similarity in signal dynamics complements the
discriminative results and illustrates the ability of our
TPP-based sampler to construct irregular observation sequences.

\section{Effect of the TPP-Based Training Paradigm}
\label{appendix:training_paradigm}

\begin{table*}[!t]
\centering
{\small
\setlength{\tabcolsep}{3pt}
\begin{tabular}{lcccccccc}
\toprule
\multirow{2}{*}{Paradigm}
& \multicolumn{2}{c}{Human Activity}
& \multicolumn{2}{c}{USHCN}
& \multicolumn{2}{c}{PhysioNet'12}
& \multicolumn{2}{c}{MIMIC-III} \\
\cmidrule(lr){2-3}
\cmidrule(lr){4-5}
\cmidrule(lr){6-7}
\cmidrule(lr){8-9}
& \shortstack{MSE\\($\times 10^{-3}$)}
& \shortstack{MAE\\($\times 10^{-2}$)}
& \shortstack{MSE\\($\times 10^{-1}$)}
& \shortstack{MAE\\($\times 10^{-1}$)}
& \shortstack{MSE\\($\times 10^{-3}$)}
& \shortstack{MAE\\($\times 10^{-2}$)}
& \shortstack{MSE\\($\times 10^{-2}$)}
& \shortstack{MAE\\($\times 10^{-2}$)} \\
\midrule
MCAR+Value
& 2.76 $\pm$ 0.04
& 3.31 $\pm$ 0.09
& 4.71 $\pm$ 0.08
& 3.54 $\pm$ 0.08
& 5.06 $\pm$ 0.09
& 3.85 $\pm$ 0.07
& 1.22 $\pm$ 0.12
& 5.80 $\pm$ 0.10 \\
TPP+Value
& 2.63 $\pm$ 0.05
& 3.26 $\pm$ 0.09
& 4.20 $\pm$ 0.06
& 3.13 $\pm$ 0.05
& 4.74 $\pm$ 0.05
& 3.62 $\pm$ 0.06
& 1.14 $\pm$ 0.07
& 5.75 $\pm$ 0.03 \\
\midrule
MCAR+Latent
& 2.45 $\pm$ 0.05
& 3.17 $\pm$ 0.03
& 4.60 $\pm$ 0.07
& 3.11 $\pm$ 0.10
& 4.92 $\pm$ 0.03
& 3.66 $\pm$ 0.07
& 1.08 $\pm$ 0.05
& 5.31 $\pm$ 0.07 \\
TPP+Latent
& \textbf{2.34 $\pm$ 0.03}
& \textbf{3.02 $\pm$ 0.02}
& \textbf{4.07 $\pm$ 0.05}
& \textbf{2.81 $\pm$ 0.07}
& \textbf{4.61 $\pm$ 0.01}
& \textbf{3.57 $\pm$ 0.02}
& \textbf{1.02 $\pm$ 0.03}
& \textbf{5.23 $\pm$ 0.05} \\
\bottomrule
\end{tabular}}
\caption{Comparison of training paradigms combining MCAR
or TPP-based sampling with value or latent-state forwarding
across four datasets. Lower is better. Best results are in
\textbf{bold}.}
\label{tab:training_paradigm}
\end{table*}

\paragraph{Comparison of training paradigms.}
To investigate the contributions of TPP-based sampling and
latent-state forwarding, we conduct a $2\times2$ comparison
across four training paradigms.
The MCAR baseline uses random point and block dropout
\citep{wang2025deep}, whereas the TPP sampler generates training
views from a learned observation process fitted to naturally
irregular training data.
Value forwarding passes imputed values to the downstream
forecaster, while latent-state forwarding directly transfers
latent representations.
All configurations use Crossformer as the downstream forecaster
and follow the main experimental protocol.

Table~\ref{tab:training_paradigm} shows that TPP-based sampling
consistently improves forecasting performance over MCAR
masking under both forwarding strategies.
Similarly, latent-state forwarding consistently achieves lower
MSE and MAE than value forwarding under both sampling strategies.
Combining the two designs, TPP+Latent achieves the best results
across all four datasets and both evaluation metrics.
In particular, under latent-state forwarding, TPP-based sampling
reduces MSE from 4.60 to 4.07 (11.5\%) on USHCN and from
2.45 to 2.34 (4.5\%) on Human Activity.
These results support the complementary benefits of learned
observation-pattern sampling and latent-state forwarding.

\begin{table}[!t]
\centering
{\small
\setlength{\tabcolsep}{4pt}
\begin{tabular}{cccc}
\toprule
\shortstack{Additional\\Missing Rate}
& \shortstack{MCAR\\+Latent}
& \shortstack{TPP\\+Latent}
& \shortstack{MSE\\Reduction (\%)} \\
\midrule
0\%
& 2.45 $\pm$ 0.05
& \textbf{2.34 $\pm$ 0.03}
& 4.5 \\
10\%
& 2.54 $\pm$ 0.11
& \textbf{2.41 $\pm$ 0.07}
& 5.1 \\
20\%
& 2.78 $\pm$ 0.19
& \textbf{2.54 $\pm$ 0.08}
& 8.7 \\
40\%
& 3.18 $\pm$ 0.24
& \textbf{2.78 $\pm$ 0.16}
& 12.5 \\
\bottomrule
\end{tabular}}
\caption{Robustness to additional mixed point-wise and
block missingness on Human Activity. MSE is reported in
$\times 10^{-3}$. Relative reductions are calculated from
unrounded mean MSE values with respect to MCAR+Latent.}
\label{tab:missingness_robustness}
\end{table}

\paragraph{Robustness to shifted missingness patterns.}
To evaluate robustness to changes in test-time missingness
patterns, we introduce additional missingness into the naturally
irregular Human Activity test data by mixing point-wise and
contiguous-block removal at rates of 10\%, 20\%, and 40\%.
The removal is applied only to originally observed entries
in the historical inputs, while the forecasting targets remain
unchanged.
Both trained models are evaluated using identical additional
missingness masks without retraining.

As shown in Table~\ref{tab:missingness_robustness},
TPP+Latent consistently outperforms MCAR+Latent across
all missingness levels.
The relative MSE reduction increases from 4.5\% under the
original test condition to 5.1\%, 8.7\%, and 12.5\% under
additional missingness rates of 10\%, 20\%, and 40\%,
respectively.
The increasing performance advantage highlights the robustness
of TPP-based training under increasingly severe missingness
perturbations.

\section{Autoregressive Sampling Procedure}
\label{appendix:sampling}

After training, the sampler is frozen and used to generate structured irregular views from regular-grid sequences during imputer training. Given a regular-grid sequence $\mathbf{X} \in \mathbb{R}^{T \times V}$ with timestamps $\boldsymbol{\tau} = [\tau_1, \ldots, \tau_T]$, the sampler autoregressively scans each grid step and decides which variables to observe, producing an irregular event sequence $\mathcal{E} = \{(t_l, \mathbf{v}_l, \mathbf{m}_l)\}_{l=1}^{L}$ that mimics the structured missingness of real-world data.

The raw intensity score of variable $j$ at time $t$ is computed as (reproduced from the main text):
\begin{equation}
\begin{aligned}
\tilde{\lambda}^{(j)}(t \mid \mathcal{H}_t)
&= \underbrace{b_j \exp(-a_j \Delta t)}_{\text{time-modulated base}} \\
&\quad + \underbrace{f_j\!\left([\mathbf{h};\, \Delta t]\right)}_{\text{neural}} \\
&\quad + \underbrace{c^{(j)}\!\left(\mathbf{h},\, \{\mathbf{h}^{(i)}\}_{i \neq j}\right)}_{\text{cross-variable}},
\end{aligned}
\label{eq:intensity}
\end{equation}
where $\mathbf{h}$ encodes the most recent event strictly before $t$, $\Delta t$ is the elapsed time since that event, and $\mathbf{h}^{(i)} = \mathbf{h} + \eta \mathbf{e}_i$. As in the main text, $b_j=\mathrm{softplus}(\tilde b_j)$, $a_j=\mathrm{softplus}(\tilde a_j)$, and $r_j=\exp(\tilde r_j)$ are positive.

\begin{samepage}
The effective intensity used in both the variable-wise composite log-likelihood and sampling is
\begin{equation}
\lambda^{(j)}(t\mid\mathcal{H}_t)
= \mathrm{softplus}\!\left(r_j\tilde{\lambda}^{(j)}(t\mid\mathcal{H}_t)\right)+\epsilon,
\end{equation}
\end{samepage}
where $\epsilon>0$. The outer Softplus permits signed cross-variable scores while ensuring a valid positive intensity. The sum of variable-wise log-likelihoods is a composite objective, not a joint likelihood over simultaneous observation masks.

\paragraph{Initialization.}
For a fully observed reference grid, the first grid step $\tau_1$ is initialized with $\mathbf{m}_1=\mathbf{1}$. For a partially observed reference grid, initialization is restricted to the available entries, as indicated by $\mathbf{A}_{1,j}$.

\paragraph{Per-step sampling.}
At each subsequent grid step $\tau_i$ ($i \geq 2$), the encoder processes all events accumulated so far to produce the current history encoding $\mathbf{h}$. The effective intensity $\lambda^{(j)}$ is obtained from Eq.~\eqref{eq:intensity} using the positive parameterization above. The observation probability of variable $j$ at $\tau_i$ is:
\begin{equation}
\begin{aligned}
p_j(\tau_i)
&= \bigl(1 - e^{-\lambda^{(j)} \Delta\tau_i}\bigr)\\
&\quad \cdot \bigl(1 - e^{-\gamma_j \Delta t_{j,i}^{\mathrm{gap}}}\bigr),
\end{aligned}
\label{eq:sampling_prob}
\end{equation}
where $\lambda^{(j)}=\lambda^{(j)}(\tau_i\mid\mathcal{H}_{\tau_i})$, $\Delta\tau_i=\tau_i-\tau_{i-1}$ is the grid interval, and $\Delta t_{j,i}^{\mathrm{gap}}$ is the elapsed time since variable $j$ was last sampled.

The first factor is the probability of at least one event under a locally constant intensity approximation over an interval of length $\Delta\tau_i$. The second factor implements gap regularization, reducing the observation probability for short variable-specific gaps. The non-negative coefficient $\gamma_j=\mathrm{softplus}(\tilde{\gamma}_j)$ is fixed during view generation. The resulting probability lies in $[0,1]$; the gap factor is an additional adjustment for discrete sampling rather than a term in the continuous-time likelihood.

\paragraph{Event construction.}
Conditioned on the shared preceding history, each variable is sampled via:
\begin{equation}
o_j(\tau_i) \sim \mathrm{Bernoulli}(p_j(\tau_i)).
\end{equation}
For available reference values, the input-view mask is $\mathbf{O}_{i,j}=\mathbf{A}_{i,j}o_j(\tau_i)$, with $\mathbf{A}_{i,j}=1$ on a fully observed grid. If at least one entry is retained, an event is appended at $t_l=\tau_i$ with the reference vector $\mathbf{v}_l=\mathbf{x}_i$ and mask $\mathbf{m}_l=[\mathbf{O}_{i,1},\ldots,\mathbf{O}_{i,V}]^\top$. Only the retained values are accessible to the causal encoder; withheld entries are replaced by the missing token. Empty steps produce no event. Conditional Bernoulli sampling does not imply unconditional independence of variables, since the probabilities depend on the shared history.

\paragraph{Output.}
Scanning all $T$ steps yields an irregular event sequence with $L\leq T$, which is passed to the imputer as a structured training view. This procedure changes the observation pattern without supplying unavailable reference values or future observations to the encoder.

\section{Statistical Significance Tests}
\label{appendix:significance}

\begin{table}[!t]
\centering
\setlength{\tabcolsep}{1mm}
{\small
\resizebox{\columnwidth}{!}{
\begin{tabular}{l|cc|cc|cc|cc}
\toprule
\multirow{2}{*}{Dataset}
& \multicolumn{2}{c|}{vs.\ HyperIMTS}
& \multicolumn{2}{c|}{vs.\ VIMTS}
& \multicolumn{2}{c|}{vs.\ T1}
& \multicolumn{2}{c}{vs.\ CSDI} \\
& MSE & MAE & MSE & MAE & MSE & MAE & MSE & MAE \\
\midrule
Human Activity
& \dag & $\backslash$
& \ddag & \ddag
& \dag & \ddag
& \ddag & \ddag \\
USHCN
& \ddag & \ddag
& \ddag & $\backslash$
& \ddag & \dag
& \ddag & \ddag \\
PhysioNet'12
& $\backslash$ & $\backslash$
& \dag & $\backslash$
& \ddag & \dag
& \dag & $\backslash$ \\
MIMIC-III
& \ddag & \ddag
& \ddag & \ddag
& \dag & \dag
& $\backslash$ & \dag \\
\bottomrule
\end{tabular}}}
\caption{Paired $t$-test results comparing PRISM against
HyperIMTS, VIMTS, and two imputation methods (T1, CSDI)
paired with Crossformer.
\ddag: $p < 0.01$;
\dag: $p < 0.05$;
$\backslash$: not significant at the reported threshold.}
\label{tab:significance}
\end{table}

We report paired $t$-tests across five runs with matched
random seeds and data splits for four competitors:
HyperIMTS, VIMTS, T1, and CSDI. T1 and CSDI are paired
with Crossformer. Each test compares the paired errors
of PRISM and the corresponding method on a dataset
and metric.

Table~\ref{tab:significance} reports significance at the
indicated nominal thresholds. Overall, 25 of the 32
comparisons are statistically significant at $p<0.05$,
including 5 of 8 comparisons against HyperIMTS,
6 of 8 against VIMTS, all 8 against T1, and 6 of 8
against CSDI. These results provide statistical evidence
of differences between PRISM and the selected competitors
across most datasets and metrics. The remaining seven
comparisons are not significant at the reported threshold.
These results apply to the listed comparisons; they do not
establish significance against other forecasting baselines.

\section{Training Details and Optimization Objectives}
\label{appendix:training_details}

\subsection{Dual-View Training Scheme}
The imputer is trained on paired irregular views generated by the frozen Stage-I sampler. Given a training reference grid, the sampler is queried twice with independent stochasticity, producing views $\mathcal{E}_1$ and $\mathcal{E}_2$ of the \emph{same} series. The two views expose different subsets of available observations. Each view is independently passed through the imputer to produce latent states $\mathbf{s}_t$ and decoded Gaussian parameters $(\boldsymbol{\mu}_t,\boldsymbol{\sigma}_t)$. The observation mask and reconstruction targets are defined separately for each view.

For reconstruction supervision, let $\mathbf A$ be availability and $\mathbf S$ the sampler keep-mask. Only available reference entries are placed on the grid. The input mask is $\mathbf O=\mathbf A\odot\mathbf S$ and the target mask is $\mathbf M=\mathbf A\odot(1-\mathbf S)=\mathbf A-\mathbf O$, with $\mathcal M=\{(t,j):\mathbf M_{t,j}=1\}$. Naturally missing entries are excluded; on a complete reference grid, $\mathbf{A}_{t,j}=1$ and the mask reduces to $1-\mathbf{O}_{t,j}$. NLL and MAE are averaged over valid targets, while the difference term additionally requires an available predecessor.

\subsection{Loss Components}
The full objective aggregates five terms:
\begin{equation}
\begin{aligned}
\mathcal{L}
&= w_1 \mathcal{L}_{\mathrm{NLL}}
+ w_2 \mathcal{L}_{\mathrm{MAE}}
+ w_3 \mathcal{L}_{\Delta}\\
&\quad + w_4 \mathcal{L}_{\mathrm{SWD}}
+ w_5 \mathcal{L}_{\mathrm{smooth}}.
\end{aligned}
\end{equation}
Reconstruction terms use valid target sets, while SWD and smoothness regularize the latent states. The following formulas apply to nonempty target sets.

\paragraph{Gaussian negative log-likelihood ($\mathcal{L}_{\mathrm{NLL}}$).}
The auxiliary decoding head outputs a per-entry Gaussian with mean $\mu_{t,j}$ and positive standard deviation $\sigma_{t,j}$. Up to an additive constant, its negative log-likelihood is:
\begin{equation}
\mathcal{L}_{\mathrm{NLL}}
= \frac{1}{|\mathcal{M}|}
\sum_{(t,j)\in\mathcal{M}}
\left(
\frac{(x_{t,j}-\mu_{t,j})^2}{2\sigma_{t,j}^2}
+ \log\sigma_{t,j}
\right),
\end{equation}
where $x_{t,j}$ is the available reference value at target entry $(t,j)$. The predicted standard deviation describes the modeled conditional dispersion; calibration requires separate empirical assessment.

\paragraph{Mean absolute error ($\mathcal{L}_{\mathrm{MAE}}$).}
An absolute-error point-estimation term complements the NLL:
\begin{equation}
\mathcal{L}_{\mathrm{MAE}}
= \frac{1}{|\mathcal{M}|}
\sum_{(t,j)\in\mathcal{M}}
\bigl| x_{t,j}-\mu_{t,j} \bigr|.
\end{equation}

\paragraph{First-difference consistency ($\mathcal{L}_{\Delta}$).}
To match local temporal dynamics rather than only static values, we penalize discrepancies in first-order differences along the time axis:
\begin{equation}
\mathcal{L}_{\Delta}
= \frac{1}{|\mathcal{M}_\Delta|}
\sum_{(t,j)\in\mathcal{M}_\Delta}
\bigl|
(\mu_{t,j}-\mu_{t-1,j}) - (x_{t,j}-x_{t-1,j})
\bigr|,
\end{equation}
where $\mathcal{M}_\Delta=\{(t,j)\in\mathcal{M}:t\geq2,\ \mathbf{A}_{t-1,j}=1\}$ requires available reference values at both adjacent grid steps.

\paragraph{Dual-view state consistency ($\mathcal{L}_{\mathrm{SWD}}$).}
This term encourages the latent states inferred from the two irregular views of the same series to remain distributionally consistent via the Sliced Wasserstein Distance (SWD). Let $\mathbf{S}_1, \mathbf{S}_2 \in \mathbb{R}^{N \times d_s}$ collect the $N$ latent states from the two views. For $P$ random unit projections $\{\boldsymbol{\theta}_p\}_{p=1}^{P}$, each view is projected onto $\boldsymbol{\theta}_p$ and the resulting scalars are sorted:
\begin{equation}
\begin{aligned}
\mathcal{L}_{\mathrm{SWD}}
&= \frac{1}{P}\sum_{p=1}^{P}\frac{1}{N}\sum_{n=1}^{N}\\
&\quad \left|
\begin{aligned}
&\mathrm{sort}(\mathbf{S}_1\boldsymbol{\theta}_p)_n\\
&-\mathrm{sort}(\mathbf{S}_2\boldsymbol{\theta}_p)_n
\end{aligned}
\right|,
\end{aligned}
\end{equation}
where $\mathrm{sort}(\cdot)_n$ denotes the $n$-th smallest projected value. Unlike point-wise MSE, SWD compares empirical projected distributions without requiring pointwise alignment; it encourages distributional consistency rather than equality of time-aligned states.

\paragraph{Latent smoothness ($\mathcal{L}_{\mathrm{smooth}}$).}
An optional regularizer discourages abrupt fluctuations between adjacent latent states on the regular grid:
\begin{equation}
\mathcal{L}_{\mathrm{smooth}}
= \frac{1}{T-1}\sum_{t=2}^{T}
\bigl\| \mathbf{s}_t - \mathbf{s}_{t-1} \bigr\|_2^2.
\end{equation}
This term imposes a smoothness prior on the latent trajectory. Its suitability depends on the temporal resolution and the underlying dynamics, since excessive smoothing can suppress genuine abrupt changes. Setting $w_5=0$ disables this regularizer, as in the configuration listed in Table~\ref{tab:hyperparameters}.

\section{Implementation Details and Hyperparameters}
\label{appendix:hyperparameters}

Table~\ref{tab:hyperparameters} lists the reported architecture, loss weights, and optimization settings. The hidden and forwarded latent dimensions are both 128. Following the main experimental protocol, preprocessing statistics and the sampler are fitted using the training split, and forecasting inputs are restricted to the history window. The imputer and sampler encoders share an architecture but not parameters.

The value-space and latent-state comparison uses two output modes of the same imputer, as described in the main paper. The coarse-memory construction follows the query-causal definition: for query $\tau_t$, the prefix $\mathcal{B}_k(t)$ contains only events in bin $k$ with $t_l<\tau_t$. A nonempty prefix is assigned the timestamp of its latest included event; empty prefixes are masked. The Top-$K$ mechanism limits each attention aggregation to the selected causal memory items.

\begin{table}[!t]
\centering
\setlength{\tabcolsep}{6pt}
{\small
\begin{tabular}{lc}
\toprule
\textbf{Hyperparameter} & \textbf{Value} \\
\midrule
\multicolumn{2}{l}{\textit{Architecture}} \\
Hidden dimension $d$ & 128 \\
Latent state dimension $d_s$ & 128 \\
Encoder blocks $N_{\mathrm{enc}}$ & 3 \\
Decoder blocks $N_{\mathrm{dec}}$ & 2 \\
Attention heads $H$ & 4 \\
Fine-memory top-$K$ & 32 \\
Coarse-memory top-$K$ & 16 \\
Time buckets $B_{\mathrm{time}}$ & 16 \\
Max relative distance & 512 \\
Coarse bin width $\Delta_{\mathrm{bin}}$ & 8 \\
Variable embedding scale $\eta$ & 0.1 \\
Dropout & 0.1 \\
\midrule
\multicolumn{2}{l}{\textit{Loss weights}} \\
$w_1$ (NLL) & 1.0 \\
$w_2$ (MAE) & 0.1 \\
$w_3$ (first-difference) & 0.2 \\
$w_4$ (SWD) & 0.05 \\
$w_5$ (smoothness) & 0.0 \\
\midrule
\multicolumn{2}{l}{\textit{Optimization (Imputer)}} \\
Optimizer & AdamW \\
Learning rate & $2\times10^{-4}$ \\
Batch size & 16 \\
Gradient clipping & 1.0 \\
Training epochs & 1000 \\
Early-stopping patience & 20 \\
\midrule
\multicolumn{2}{l}{\textit{Optimization (Sampler)}} \\
Optimizer & AdamW \\
Learning rate & $1\times10^{-3}$ \\
Weight decay & $1\times10^{-5}$ \\
Gradient clipping & 5.0 \\
MC integration samples & 200 \\
Initial sampling rate & 0.4 \\
\bottomrule
\end{tabular}}
\caption{Reported architecture, loss weights, and optimization settings.}
\label{tab:hyperparameters}
\end{table}

\section{Downstream Model Adaptation and Training Protocol}
\label{appendix:downstream_adaptation}

\paragraph{Input representations.}
The downstream forecasters operate on precomputed regular-grid
representations from PRISM, with the imputer frozen throughout
downstream training.
The value-space setting takes imputed values in $\mathbb{R}^{V}$
as input, whereas the latent-state setting directly takes
$\mathbf{s}_t \in \mathbb{R}^{d_s}$.
Both settings predict future observations in the original
$V$-dimensional value space.

\paragraph{Downstream adaptation.}
For iTransformer, both forwarding strategies adopt the same
inverted embedding mechanism and Transformer encoder, treating
each input channel as a token.
For SAMformer, we preserve RevIN, channel-wise attention,
and the linear forecasting head.
For Crossformer, we retain the dimension-segment-wise embedding
and encoder-decoder architecture.
In the latent-state setting, the input channel dimension is
set to $d_s$, and a trainable linear output projection maps
the predicted representations from $d_s$ to $V$.
This lightweight adaptation enables the downstream models to
operate directly on latent states without additional nonlinear
adaptation modules.

\paragraph{Training protocol.}
The downstream forecasters and their output projections are
optimized jointly using masked forecasting MSE, with supervision
restricted to observed target entries.
iTransformer and Crossformer adopt Adam, while SAMformer employs
sharpness-aware minimization (SAM) with Adam as its base optimizer,
$\rho=0.5$, and weight decay of $10^{-5}$.
The default learning rate is $10^{-3}$, with a maximum of
1000 epochs and early-stopping patience of 10.

\section{Uncertainty Estimation under Sparse Observations}
\label{appendix:uncertainty}

We evaluate the uncertainty estimates of the pretrained
dual-scale imputer from our ETTm1 ablation experiments,
which uses an adapted sampler transferred from USHCN.
We randomly select 200 test windows and introduce additional
missingness through point-wise masking with probability 0.2
and an eight-step contiguous block per variable.
The imputer remains frozen, and predictions are conditioned
only on retained observations preceding each query.

We evaluate 5,023 held-out target entries, grouped according
to the temporal distance from the most recent retained
observation of the corresponding variable.
We report the mean predicted standard deviation, empirical
coverage at nominal levels of 50\%, 80\%, and 95\%, and
calibration error (CE), defined as the mean absolute
deviation between empirical and nominal coverage rates.

\begin{table}[!t]
\centering
{\small
\setlength{\tabcolsep}{3pt}
\begin{tabular}{lrrrrrr}
\toprule
Gap & $N$ & Mean $\sigma$ & $C_{50}$ & $C_{80}$ & $C_{95}$ & CE \\
\midrule
1--2 & 3624 & 0.5600 & 40.18 & 65.56 & 83.25 & 12.00 \\
3--5 & 745  & 0.6063 & 37.05 & 63.49 & 82.15 & 14.11 \\
$\geq$6 & 654 & 0.6775 & 37.31 & 61.77 & 82.57 & 14.45 \\
\midrule
Overall & 5023 & 0.5822 & 39.34 & 64.76 & 83.00 & 12.63 \\
\bottomrule
\end{tabular}}
\caption{Uncertainty evaluation on ETTm1 across observation
gap groups measured in grid steps. $N$ denotes the number
of evaluated targets, $C_p$ denotes empirical coverage
(\%) at nominal level $p$, and CE is measured in
percentage points.}
\label{tab:uncertainty}
\end{table}

Table~\ref{tab:uncertainty} shows that the mean predicted
standard deviation increases from 0.5600 to 0.6775 as
the observation gap increases, corresponding to a 21.0\%
increase from short to long gaps.
This trend demonstrates the ability of the imputer to adapt
its uncertainty estimates to varying observation densities,
assigning higher uncertainty when historical evidence is
sparser.

\section{Limitations and Future Work}
\label{appendix:limitations}

We discuss limitations of PRISM and directions for further development.

\paragraph{Behavior under extreme observation sparsity.}
All imputation-based methods are limited by available observational evidence. In regions with long observation gaps, both fine- and coarse-grained memories become sparse, increasing reliance on learned temporal patterns. The auxiliary Gaussian head provides a conditional dispersion estimate $\sigma_{t,j}$, but the presence of this output does not guarantee calibrated intervals or distinguish aleatoric from epistemic uncertainty. Assessing uncertainty across gap lengths and missingness regimes, and improving long-range context modeling, are important directions.

\paragraph{Modeling of variable interactions and observation patterns.}
The matrix $\mathbf{A}\in\mathbb{R}^{V\times V}$ encodes fixed interaction weights, complemented by a history-dependent gate and interaction MLP. The non-uniform weights in Figure~\ref{fig:sampler_qualitative}(b) illustrate learned interaction structure, but do not identify causal dependencies. PRISM models the observation process conditional on observable history rather than identifying missingness dependencies on unobserved values. Generalization to shifted observation regimes and more flexible context-dependent interaction models warrants further study.

\paragraph{Applicability across data regimes and downstream architectures.}
PRISM targets irregular training data and regular-grid forecasting backbones with compatible latent interfaces. Direct forwarding avoids an intermediate value projection but may require backbone-specific input adaptation; comparisons do not imply universal compatibility or isolate all effects of representation capacity. Extending PRISM to hybrid data regimes, alternative tokenization schemes, and tightly coupled convolutional stems is a direction for future work.